\pdfoutput=1
\documentclass[11pt]{article}

\usepackage[preprint]{acl}

\usepackage{times}
\usepackage{latexsym}
\usepackage[T1]{fontenc}
\usepackage[utf8]{inputenc}
\usepackage{microtype}
\usepackage{inconsolata}

\usepackage{amsmath,amssymb,amsfonts}
\usepackage{graphicx}
\usepackage{booktabs}
\usepackage{array}
\usepackage{tabularx}
\usepackage{url}
\usepackage{algorithm}
\usepackage{algpseudocode}

\algrenewcommand\algorithmicrequire{\textbf{Input}}
\algrenewcommand\algorithmicensure{\textbf{Output}}
\graphicspath{{figures/}}

\title{BridgeChain: Online Bridge-Evidence Recovery for \\ Constant-Budget KV Cache Compression}

\author{
Jinhua Cui\textsuperscript{1,2} \quad Sitong Wang\textsuperscript{1} \quad Shiqiang Nie\textsuperscript{3} \\
\bfseries Song Liu\textsuperscript{3} \quad Debin Liu\textsuperscript{4} \quad Laurence T. Yang\textsuperscript{4} \\[3pt]
{\small \textsuperscript{1}Huazhong University of Science and Technology} \\
{\small \textsuperscript{2}State Key Lab of Processors, Institute of Computing Technology, Chinese Academy of Sciences} \\
{\small \textsuperscript{3}Xi'an Jiaotong University \quad \textsuperscript{4}Zhengzhou University}
}

\begin{document}
\maketitle

\begin{abstract}
Query-aware key-value (KV) cache compression evicts prefix tokens using direct attention from a trailing observation window, and often discards downstream bridge evidence that shares weak direct attention with the question in multi-hop reasoning. This paper proposes BridgeChain, a training-free online recovery method with zero extra forward passes and a fixed retained-prompt KV budget. Because streaming attention already produces the row-wise causal log-sum-exp (LSE), BridgeChain buffers these statistics on a compact set of probed layers and reconstructs arbitrary attention columns on demand in linear memory. Guided by anchor saliency at the prompt tail, BridgeChain sets a per-head replacement quota, traces linked clauses forward and backward while suppressing diffuse template interference, and swaps low-score base slots one-to-one without overwriting retained on-chain evidence. Across three models and four compressors, BridgeChain raises 16K five-hop entity recall by 9.66 percentage points and unseen LONGCODEU DRA identifier F1 by 9.05 percentage points on average. BridgeChain preserves general long-context accuracy while adding 3.30\% time-to-first-token overhead at 16K.
\end{abstract}

\section{Introduction}
\label{sec:intro}

\begin{figure*}[t]
\centering
\includegraphics[width=0.92\textwidth]{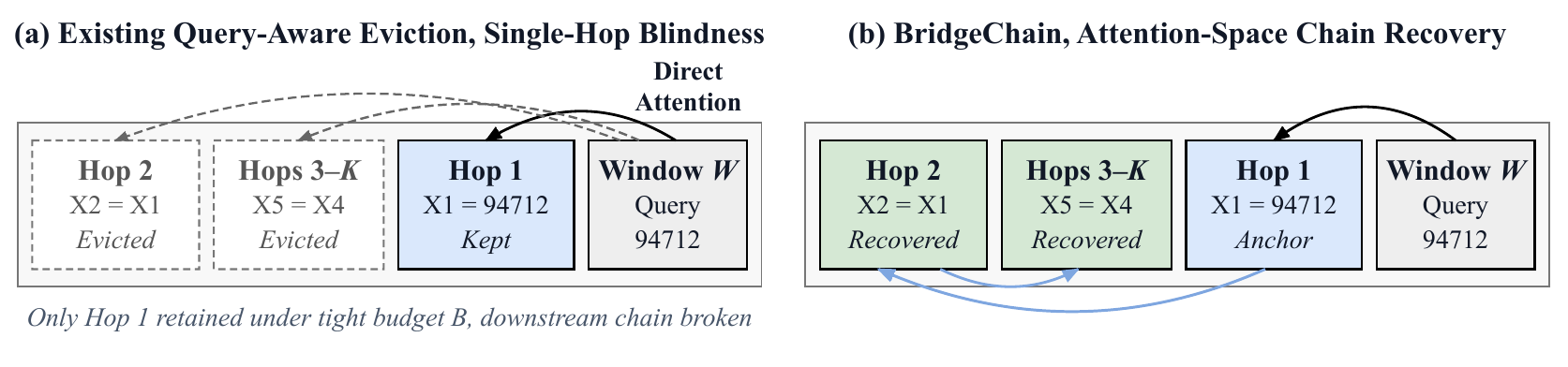}
\caption{Direct trailing-window KV eviction versus BridgeChain under tight per-head KV budgets. (a) Window scoring keeps Hop~1 \texttt{X1 = 94712} while evicting downstream clauses. (b) BridgeChain recovers downstream clauses.}
\label{fig:concept}
\end{figure*}

Long-context question answering (QA) and repository understanding require large language models to integrate evidence scattered across tens of thousands of tokens \citep{trivedi2022musique, hsieh2024ruler, li2025longcodeu}. To control memory cost, query-aware key-value (KV) cache compressors such as SnapKV \citep{li2024snapkv}, PyramidKV \citep{cai2024pyramidkv}, GraphKV \citep{li2025graphkv}, and Ada-KV \citep{feng2024adakv} keep a fixed slot budget via direct attention from a trailing observation window and evict the remaining prefix. Compression occurs before decoding, and the question usually names only the starting entity, sharing weak direct attention with downstream bridge and answer clauses. As Figure~\ref{fig:concept}(a) shows, direct scoring keeps Hop-1 \texttt{X1 = 94712} while evicting \texttt{X2 = X1} through \texttt{X5 = X4}. On 16K shuffled five-hop variable tracking on Qwen2.5-7B under a tight per-head KV budget of 256 slots, full-chain exact match (Exact-5) falls from 84.0\% with an uncompressed KV cache (Full KV) to between 0.0\% and 8.0\% across the four compressors, while widening the window crowds out prefix slots.

Although the question attends weakly to downstream hops, intermediate retrieval heads already encode self-attention links between related clauses during prefill \citep{wu2025retrieval}. Because streaming attention already produces each row normalizer as the causal log-sum-exp (LSE) \citep{dao2024flashattention2}, any column of later queries attending to an anchor key can be recomputed on demand in $O(N)$ memory, turning the causal mask from a blocker into a free index. Building on this insight, BridgeChain reuses prefill causal LSE to recover evicted downstream clauses bidirectionally from question anchors via one-to-one replacement within each head budget, as Figure~\ref{fig:concept}(b) shows.

This paper makes three contributions. First, this paper quantifies hop-by-hop defining-clause loss across query-aware compressors under tight KV budgets. Second, this paper proposes BridgeChain, a training-free single-prefill recovery method with zero extra forward passes, linear transient memory via fused kernels, and strict protection of already retained on-chain evidence. Third, evaluation across three models, four compressors, and nine benchmarks maps the operating regime of BridgeChain, showing strong gains on explicit dependency chains and code tracing, zero degradation on general tasks, and a retention-versus-answer gap on long-prose QA in MuSiQue.

\begin{figure*}[t]
\centering
\includegraphics[width=0.97\textwidth]{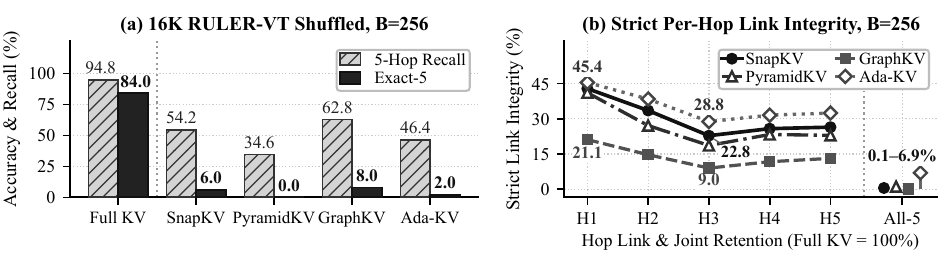}
\caption{Downstream multi-hop degradation on Qwen2.5-7B-Instruct at per-head KV budget $B=256$ over 16K RULER-VT Shuffled prompts. (a) Full-chain Exact-5 accuracy. (b) Strict defining-clause link integrity per hop and joint all-5-link retention.}
\label{fig:motivation_emp}
\end{figure*}

\section{Background and Motivation}
\label{sec:problem}

\paragraph{Query-aware KV cache eviction.}
Consider a grouped-query attention (GQA) decoder with $L$ layers, $H_q$ query heads, $H_{\text{kv}}$ KV heads, and head dimension $D$, whose BF16 prompt cache occupies $2 L H_{\text{kv}} N D$ elements for length $N$. For layer $l$, KV head $h$, and in-group query head $g$, the compressor averages causal attention $P_{\text{win}}^{(l)}(h,g,w,j)$ from trailing window $w \in [0, W)$ to prefix $j \in [0, N-W)$ over $g$ and $w$, then applies odd-kernel pooling $k=5$ to obtain $s_1^{(l)}(h,j) = \operatorname{AvgPool1D}_{k}(\bar{P}_{\text{win}}^{(l)}(h,j))$. Under per-head budget $B_{l,h}$ with mean $B$, the compressor protects $S=4$ leading sink slots \citep{xiao2024streamingllm} and the trailing $W=64$ window as $\mathcal{F}$, leaving $U_{l,h} = \max(0, B_{l,h} - |\mathcal{F}|)$ free slots. SnapKV uses uniform budgets, PyramidKV favors shallow layers, Ada-KV allocates per-head slots by attention concentration, and GraphKV penalizes key-vector redundancy.

\paragraph{Downstream evidence retention loss.}
To diagnose Figure~\ref{fig:motivation_emp}(a), we inspect eight evenly spaced interior layers on 100 16K RULER variable-tracking (VT) \citep{hsieh2024ruler} prompts on Qwen2.5-7B-Instruct \citep{qwen2024qwen25} at per-head budget $B=256$. Strict Link Integrity at hop $m$ requires keeping all subwords of the left-hand variable and its right-hand source, including the numeric value at hop 1, in the $m$-th defining clause. Figure~\ref{fig:motivation_emp}(b) shows retention falls to between 9.0\% and 28.8\% at hop 3, stays between 11.7\% and 32.4\% at hops 4 and 5, and reaches only 0.1\% to 6.9\% jointly across all five hops in a single head. Reallocating slots across layers or heads alone does not eliminate this blind spot.

\paragraph{Two obstacles to reusing prefill attention.}
Tracing prefill self-attention from a hop-1 anchor without extra forward passes or quadratic memory faces two obstacles. First, the causal mask blocks an earlier anchor, such as hop 1 near 7K, from attending forward to hop 2 near 13K. That link appears only when the 13K query attends back to the 7K key, requiring a vertical column scan over later queries without materializing the $N \times N$ matrix. Second, high-frequency template tokens spread diffuse attention across irrelevant positions, misleading naive peak selection, whereas full-sequence normalization dilutes real bridges as $N$ grows. Short questions also leave document tokens in the trailing window and heterogeneous budgets leave narrow heads with few free slots, requiring bounded replacement.

\section{The BridgeChain Method}
\label{sec:method}

BridgeChain is a training-free online recovery mechanism with zero extra forward passes that composes with query-aware KV compressors under a fixed retained-prompt KV budget. Its four single-prefill stages appear in Appendix~\ref{app:algo_triton} Figure~\ref{fig:architecture}, with seven scanned core hyperparameters and fixed structural constants shared across all models and benchmarks in Appendix~\ref{app:setup} Table~\ref{tab:hyperparams}. Stage 1 buffers queries, keys, and causal LSE on probed layers for the first obstacle in Section~\ref{sec:problem}. Stage 2 sets a replacement quota and picks anchors from tail saliency, exiting early when no peak stands out. Stage 3 traces clauses bidirectionally in fused kernels with second-order specificity for the second obstacle. Stage 4 swaps low-score base slots one-to-one while protecting retained on-chain evidence.

\subsection{Cross-Depth Causal LSE Reuse}
\label{sec:lse_capture}

Cross-paragraph retrieval heads concentrate in the middle to upper-middle section of the decoder \citep{wu2025retrieval, cai2024pyramidkv}. Probing all layers both adds memory cost and mixes in shallow-layer local syntax and final-layer output noise. BridgeChain therefore samples $L_p$ layers evenly across an interior depth span $[\delta_{\text{lo}}, \delta_{\text{hi}}]$, excluding the shallowest syntactic layers and final output layers, to form the probed-layer set $\mathcal{P}$. The sampling fraction and default depth bounds are listed in Appendix~\ref{app:setup} Table~\ref{tab:hyperparams}.

Following FlashAttention in keeping row-level log-sum-exp for on-demand recomputation \citep{dao2024flashattention2}, Stage 1 buffers the natural-log causal $\operatorname{LSE}^{(l)}(h,g,j) = \log \sum_{t=0}^{j} \exp(q_{h,g,j}^{(l)} \cdot k_{h,t}^{(l)} / \sqrt{D})$ of probed layer $l \in \mathcal{P}$ during streaming attention, where $q_{h,g,j}^{(l)}$ and $k_{h,t}^{(l)}$ are the position-encoded query and historical keys. The buffered BF16 tensors $(Q^{(l)}, K^{(l)})$ and the FP32 $\operatorname{LSE}^{(l)}$ occupy $2 L_p N D (H_q + H_{\text{kv}}) + 4 L_p H_q N$ bytes of transient memory, which is released right after Stage 3 tracing ends or upon Stage 2 early exit. The compacted prompt KV budget stays identical to the base compressor.

\subsection{Adaptive Replacement Control from Anchor Saliency}
\label{sec:gate}

A fixed $W=64$ observation window includes trailing document tokens when the question is short and triggers false anchors, and peak magnitudes shift across model families, so a single absolute threshold does not transfer. Stage 2 restricts hop-1 scoring to the final $W_q$ prompt positions to reduce contamination from trailing document tokens. Letting $N_{\text{ctx}} = \max(S, N - W)$, Stage 2 computes the tail-focused specificity $s_{1,\text{spec}}^{(l)}(j)$ over $[S, N_{\text{ctx}})$ by Eq.~\eqref{eq:hop1_spec}.
\begin{equation}
\begin{aligned}
s_{1,\text{spec}}^{(l)}(j) &= \max_{h,g,\,w \in [W-W_q, W)} \\
&\quad \frac{P_{\text{win}}^{(l)}(h,g,w,j)^2}{\sum_{j'=S}^{N_{\text{ctx}}-1} P_{\text{win}}^{(l)}(h,g,w,j') + \varepsilon},
\end{aligned}
\label{eq:hop1_spec}
\end{equation}
The smoothing term $\varepsilon$ suppresses sink-slot perturbation and the squared numerator suppresses diffuse distributions. Over a margin-trimmed prefix interval $[a_{\text{lo}}, a_{\text{hi}})$, Stage 2 averages the top $k_c$ probed layers at each position into a cross-layer consensus curve $\bar{s}_{1,\text{spec}}(j)$. To form a backup consensus $s_{1,\text{cons}}(j)$, Stage 2 takes the maximum of $s_1^{(l)}$ over key-value heads per probed layer, normalizes by the peak, and sums across probed layers.

To transfer across models, BridgeChain uses the ratio of the dominant peak to the background. Stage 2 runs non-maximum suppression (NMS) on $\bar{s}_{1,\text{spec}}$, records the dominant peak $c_1$, masks the top $K_{\text{excl}}$ peak neighborhoods, and averages the remaining top $K_{\text{bg}}$ background positions into $\bar{b}_{\text{bg}}$. The gate then computes the peak-to-background signal-to-noise ratio $\operatorname{SNR}_1 = c_1 / (\bar{b}_{\text{bg}} + 10^{-4})$ and maps $\operatorname{SNR}_1$ to a replacement scale $\alpha$ via floor $c_{\min}$ and ramp $[\theta_{\text{lo}}, \theta_{\text{hi}}]$ in Eq.~\eqref{eq:snr_gate}.
\begin{equation}
\alpha = \mathbb{I}(c_1 \ge c_{\min}) \cdot \operatorname{clip}\!\left(\frac{\operatorname{SNR}_1 - \theta_{\text{lo}}}{\theta_{\text{hi}} - \theta_{\text{lo}}},\; 0,\; 1\right).
\label{eq:snr_gate}
\end{equation}
Here $\mathbb{I}(\cdot)$ is the indicator function. The gate acts as a piecewise-linear replacement-magnitude regulator with an activation floor rather than a multi-hop binary classifier. If $\alpha = 0$, the transient buffers are released and execution falls back to the base compressor. Otherwise, up to $A_{\max}$ starting anchors are selected from $\bar{s}_{1,\text{spec}}$ and $s_{1,\text{cons}}$, with details in Appendices~\ref{app:arch_gate} and~\ref{app:algo_triton}.

\subsection{Bidirectional Cross-Hop Tracing and Scoring}
\label{sec:triton_walk}

\begin{figure}[t]
\centering
\includegraphics[width=0.96\columnwidth]{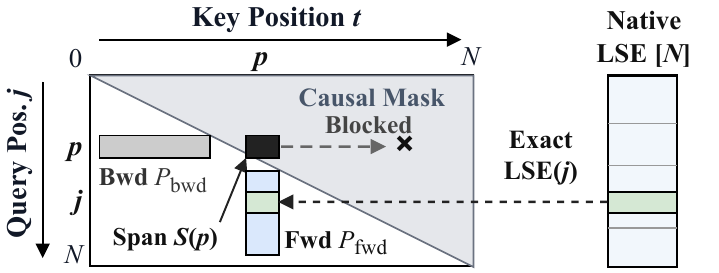}
\caption{Bidirectional causal geometry and exact LSE reuse in Eq.~\eqref{eq:exact_probs}. Backward search reads a horizontal row strip from $\mathcal{S}(p)$, while forward search reads a vertical column strip normalized row-wise by $\operatorname{LSE}(j)$.}
\label{fig:mech_causal_ipr}
\end{figure}

\paragraph{Bidirectional causal probability reconstruction.}
Stage 3 takes a local span $\mathcal{S}(p)$ of half-width $r_{\text{span}}$ centered on anchor $p$ and masks an exclusion band of radius $r_{\text{excl}}$ so tokens near the anchor are not taken as the next hop. Let $z_{u,v}^{(l)} = q_{h,g,u}^{(l)} \cdot k_{h,v}^{(l)} / \sqrt{D}$ denote the scaled dot products, as illustrated in Figure~\ref{fig:mech_causal_ipr}. Reusing the Stage-1 causal $\operatorname{LSE}^{(l)}$, the forward column-band probability $P_{\text{fwd}}^{(l)}$ from a later query $j \ge p + r_{\text{excl}}$ to a span key $s \in \mathcal{S}(p)$ and the backward row-band probability $P_{\text{bwd}}^{(l)}$ from a span query to an earlier key $j < p - r_{\text{excl}}$ follow Eq.~\eqref{eq:exact_probs} and vanish elsewhere.
\begin{equation}
\begin{aligned}
P_{\text{fwd}}^{(l)}(j\!\to\!s) &= \exp\!\big(\min(z_{j,s}^{(l)}\!-\!\operatorname{LSE}^{(l)}(j),0)\big), \\
P_{\text{bwd}}^{(l)}(s\!\to\!j) &= \exp\!\big(\min(z_{s,j}^{(l)}\!-\!\operatorname{LSE}^{(l)}(s),0)\big).
\end{aligned}
\label{eq:exact_probs}
\end{equation}
Here $\min(\cdot, 0)$ prevents rounding errors from producing probabilities above one. For true probability $P$, a naive logistic sigmoid yields $\sigma(z - \operatorname{LSE}) = P / (1 + P) \le 0.50$, which together with $\varepsilon = 0.25$ caps Eq.~\eqref{eq:edge_spec} below $\tau_2 = 0.50$ and blocks forward expansion, verified in Appendix~\ref{app:scaling_sens}.

\paragraph{Block-trimmed second-order quality scoring.}
Drawing on the inverse participation ratio (IPR), Stage 3 squares the cross-hop probability to suppress the diffuse tail, protecting sparse recurring entities while penalizing template tokens that diffuse over the whole sequence. BridgeChain splits the context into $N_{\text{blk}}$ non-overlapping blocks $\mathcal{I}_b$ of length $B_{\text{blk}}$, with forward and backward effective subsets $\mathcal{I}_b^+ = \mathcal{I}_b \cap [p + r_{\text{excl}}, N_{\text{ctx}})$ and $\mathcal{I}_b^- = \mathcal{I}_b \cap [S, p - r_{\text{excl}})$. Let $M_{b,h,g}^{(l)}(s)$ be the bidirectional second-order mass of token $s$ in block $b$. Subtracting the $K_{\text{eff}} = \min(K_{\text{trim}}, N_{\text{blk}})$ block indices $b$ with the largest mass $M_{b,h,g}^{(l)}(s)$ yields the tail background fan-out $F_{\text{tail},h,g}^{(l)}(s)$. With $\text{dir} \in \{\text{fwd}, \text{bwd}\}$ and $P_{\text{dir},h,g}^{(l)}(j, s)$ denoting $P_{\text{fwd},h,g}^{(l)}(j \to s)$ or $P_{\text{bwd},h,g}^{(l)}(s \to j)$, Eq.~\eqref{eq:l2_fanout} and Eq.~\eqref{eq:edge_spec} give the single-layer edge specificity $\sigma_{\text{dir}}^{(l)}(j)$ and the top-$k_c$ layer-averaged consensus $\overline{\operatorname{spec}}_{\text{trim}}(j)$.
\begin{equation}
\begin{aligned}
M_{b,h,g}^{(l)}(s) &= \sum_{j \in \mathcal{I}_b^+} \big(P_{\text{fwd},h,g}^{(l)}(j\!\to\!s)\big)^2 \\
&\quad + \sum_{j \in \mathcal{I}_b^-} \big(P_{\text{bwd},h,g}^{(l)}(s\!\to\!j)\big)^2, \\
F_{\text{tail},h,g}^{(l)}(s) &= \max\!\Big(0,\;\sum_{b} M_{b,h,g}^{(l)}(s) \\
&\qquad\quad - \!\!\sum_{b \in \operatorname{TopK}_{K_{\text{eff}}}}\!\! M_{b,h,g}^{(l)}(s)\Big),
\end{aligned}
\label{eq:l2_fanout}
\end{equation}
\begin{align}
\sigma_{\text{dir}}^{(l)}(j) &= \max_{h,g,\,s \in \mathcal{S}(p)} \notag \\
&\quad \frac{P_{\text{dir},h,g}^{(l)}(j, s)^2}{F_{\text{tail},h,g}^{(l)}(s) + P_{\text{dir},h,g}^{(l)}(j, s)^2 + \varepsilon}, \notag \\
\overline{\operatorname{spec}}_{\text{trim}}(j) &= \frac{1}{k_c}\!\sum_{l \in \operatorname{Top}_{k_c}(\mathcal{P},j)} \notag \\
&\quad \max\!\big(\sigma_{\text{fwd}}^{(l)}(j),\sigma_{\text{bwd}}^{(l)}(j)\big).
\label{eq:edge_spec}
\end{align}
Trimming the top $K_{\text{trim}}$ blocks preserves sparse recurring entities while suppressing diffuse tokens, and any candidate outside those blocks satisfies $F_{\text{tail}} \ge P^2$ and thus $\sigma < 0.50 = \tau_2$, combining background suppression with sparse candidate filtering.

\paragraph{Bounded branch chain assembly.}
Stage 3 walks up to $A_{\max}$ starting anchors in order, updating the global visited mask only after selecting the highest-scoring path from the current anchor, so failed branches do not constrain subsequent searches. Each unvisited anchor initializes up to $b_w$ branches above a base threshold $\tau_2$ at hop 2 and extends each greedily up to $T_{\max}$ hops, with the threshold raised by $\Delta\tau$ per hop. A candidate path $C$ with $|C| \ge 2$ aggregates per-hop scores by Eq.~\eqref{eq:chain_score} with hop-distance decay $\gamma$ and length exponent $\beta_{\text{len}}$, keeping at most $C_{\max}$ high-scoring chains. The recovered token sequence $\Pi$ is assembled core-first, placing the peak-center core tokens of each hop before the surrounding outer-ring tokens, so peripheral tokens of early hops do not crowd out core evidence of later hops under a tight quota. The full algorithm is in Appendix~\ref{app:algo_triton}.
\begin{equation}
\operatorname{Score}(C)\!=\!(|C|\!-\!1)^{-\beta_{\text{len}}}\!\sum_{m=2}^{|C|}\!\gamma^{m-2}\overline{\operatorname{spec}}_{\text{trim},m}.
\label{eq:chain_score}
\end{equation}
Block accumulation and per-split top-$K_{\text{trim}}$ tracking are fused into four Triton \citep{tillet2019triton} kernels before cross-split global merging. With $T$ total steps, the added tracing buffer $O(L_p N D (H_q + H_{\text{kv}}))$ and band scan $O(T L_p H_q |\mathcal{S}(p)| N D)$ both grow linearly in $N$, while compacted prompt KV stays $O(B)$ per head.

\subsection{Replacement under Heterogeneous Head Budgets}
\label{sec:swap}

After releasing buffers, Stage 4 writes $\Pi$ into the fixed budget. Stage 4 sets $k_{\max}(l, h) = 0$ on the first $L_{\min}$ shallow layers and narrow heads with fewer than $F_{\min}$ free slots. On remaining candidate heads, two-tier soft routing ranks heads by $s_1^{(l)}$ long-range mass, giving weight $t_{l,h} = 1$ to the top half and half that to the rest. With $\bar{U} = \max(1, \frac{1}{L H_{\text{kv}}} \sum_{l,h} U_{l,h})$, linear narrow-head scaling $\phi_{l,h} = \min(1, U_{l,h}/\bar{U})$, replacement cap $M_{\max}$, and fraction cap $\rho_{\max}$ give Eq.~\eqref{eq:head_quota}.
\begin{align}
k_{\max}(l, h) = \operatorname{clip}\!\Big(&\operatorname{round}\!\big(\min(M_{\max}, U_{l,h}\rho_{\max}) \notag \\
&\cdot\, t_{l,h}\phi_{l,h}\alpha\big),\, 0,\, U_{l,h}\Big).
\label{eq:head_quota}
\end{align}
$\phi_{l,h} \equiv 1$ under uniform budgets and tightens smoothly on narrow heterogeneous heads. Evictable base-retained prefix slots are termed donor slots. Donor protection score $d^{(l)}(h, j)$ equals $s_1^{(l)}(h, j)$ on static-scoring compressors and reverse selection rank $U_{l,h} - r$ with $r \in \{0, \dots, U_{l,h}-1\}$ on iterative deduplicating compressors. Given base retained set $\mathcal{R}_{l,h}$, strict donor exclusion restricts donors to $\mathcal{D}_{l,h} = \mathcal{R}_{l,h} \setminus (\mathcal{F} \cup \Pi)$ so retained on-chain tokens are never overwritten. After stable sorting, Stage 4 sets $k_{l,h} = \min(k_{\max}(l,h), |\Pi \setminus \mathcal{R}_{l,h}|, |\mathcal{D}_{l,h}|)$, swaps the lowest-$d^{(l)}$ slots of $\mathcal{D}_{l,h}$ one-to-one with the first $k_{l,h}$ tokens of $\Pi \setminus \mathcal{R}_{l,h}$, and gathers the compact KV cache. This conserves capacity and satisfies $\mathcal{R}_{l,h} \cap \Pi \subseteq \mathcal{R}'_{l,h} \cap \Pi$, proved in Appendix~\ref{app:arch_gate}.

\begin{table*}[t]
\centering
\footnotesize
\setlength{\tabcolsep}{0pt}
\begin{tabular*}{\textwidth}{@{}l@{\hspace{6pt}\extracolsep{\fill}} l@{\hspace{6pt}\extracolsep{\fill}} c c@{\extracolsep{0pt}\hspace{6pt}} c@{\extracolsep{\fill}} c@{\extracolsep{0pt}\hspace{6pt}} c@{\extracolsep{\fill}} c@{\extracolsep{0pt}\hspace{6pt}} c@{\extracolsep{\fill}} c@{\extracolsep{0pt}\hspace{6pt}} c@{}}
\toprule
\textbf{Model} & \textbf{Benchmark} & \textbf{Full KV} & \multicolumn{2}{c}{\textbf{SnapKV}} & \multicolumn{2}{c}{\textbf{PyramidKV}} & \multicolumn{2}{c}{\textbf{GraphKV}} & \multicolumn{2}{c}{\textbf{Ada-KV}} \\
\cmidrule(lr){4-5} \cmidrule(lr){6-7} \cmidrule(lr){8-9} \cmidrule(lr){10-11}
 &  &  & \textbf{Base} & \textbf{Ours} & \textbf{Base} & \textbf{Ours} & \textbf{Base} & \textbf{Ours} & \textbf{Base} & \textbf{Ours} \\
\midrule
\textbf{Qwen2.5-7B} & RULER-VT Shuffled & $94.8$ & $54.2$ & $\mathbf{82.6}^*$ & $34.6$ & $\mathbf{70.8}^*$ & $62.8$ & $\mathbf{84.0}^*$ & $46.4$ & $\mathbf{83.4}^*$ \\
 & Wiki-5Hop 16K & $81.8$ & $63.2$ & $\mathbf{70.6}^*$ & $52.0$ & $\mathbf{59.0}^*$ & $68.6$ & $\mathbf{74.6}^*$ & $63.6$ & $\mathbf{71.4}^*$ \\
\midrule
\textbf{Llama-3.1-8B} & RULER-VT Shuffled & $90.2$ & $66.8$ & $73.2$ & $66.4$ & $\mathbf{73.4}^*$ & $67.6$ & $\mathbf{77.2}^*$ & $60.0$ & $\mathbf{75.2}^*$ \\
 & Wiki-5Hop 16K & $93.8$ & $77.4$ & $\mathbf{84.6}^*$ & $76.4$ & $\mathbf{83.6}^*$ & $82.0$ & $\mathbf{86.8}^*$ & $79.2$ & $\mathbf{85.4}^*$ \\
\midrule
\textbf{Qwen2.5-14B} & RULER-VT Shuffled & $96.6$ & $80.2$ & $83.2$ & $67.2$ & $71.6$ & $80.4$ & $81.4$ & $84.6$ & $85.4$ \\
 & Wiki-5Hop 16K & $88.8$ & $77.2$ & $80.0$ & $69.6$ & $70.0$ & $83.2$ & $84.0$ & $80.0$ & $\mathbf{84.0}^*$ \\
\bottomrule
\end{tabular*}
\caption{Controlled 16K 5-hop entity recall in percent at per-head KV budget $B=256$ comparing Base against BridgeChain, denoted Ours. Bold $^*$ marks paired bootstrap 95\% confidence intervals (CIs) above zero.}
\label{tab:main_multihop}
\end{table*}

\section{Experimental Setup}
\label{sec:setup}

\paragraph{Platform.}
All experiments run on one NVIDIA A100-SXM4-80GB with PyTorch 2.14.1, CUDA 13.0, Transformers 5.24.1, and Triton 3.8.0, using BF16 inference, FP32 reduction, streaming scaled dot-product attention (SDPA), and greedy decoding in shared-prefill equal-budget batches. We evaluate Qwen2.5-7B-Instruct \citep{qwen2024qwen25}, Meta-Llama-3.1-8B-Instruct \citep{dubey2024llama3}, and Qwen2.5-14B-Instruct \citep{qwen2024qwen25} against Full KV and SnapKV \citep{li2024snapkv}, PyramidKV \citep{cai2024pyramidkv}, GraphKV \citep{li2025graphkv}, and Ada-KV \citep{feng2024adakv} at primary budget $B=256$. BridgeChain wraps each compressor at equal budget against its unmodified baseline, denoted Base. Primary ablations and timing run on Qwen2.5-7B, with 14B scaling in Appendices~\ref{app:systems} and~\ref{app:scaling_sens}, and model and hyperparameter details in Appendix~\ref{app:setup}.

\paragraph{Benchmark suite.}
Evaluation spans nine benchmarks across three suites in Appendix~\ref{app:setup} Table~\ref{tab:eval_workloads}. Controlled 16K five-hop tasks comprise RULER-VT Shuffled \citep{hsieh2024ruler} and lowercase Wiki-5Hop 16K, scored by word-boundary entity recall and Exact-5 requiring all five target entities in the prediction. Real multi-hop tasks up to 22.3K tokens cover LONGCODEU DRA \citep{li2025longcodeu}, BABILong QA2 8K \citep{kuratov2024babilong}, and MuSiQue \citep{trivedi2022musique}. General tasks up to 31.5K tokens cover LongBench \citep{bai2024longbench} Qasper, NarrativeQA, LCC, and GovReport. Hyperparameters are locked on disjoint LongBench dev splits and a 25-diagnostic versus 28-unseen LONGCODEU DRA split in Appendix~\ref{app:setup}, with post-hoc sensitivity scans run only after freezing. Exact-5 uses Holm-adjusted exact McNemar tests, per-cell tables mark unadjusted 2,000-sample paired bootstrap 95\% CIs, and the global evaluation across all 108 comparisons additionally applies Benjamini-Hochberg false-discovery-rate correction at 0.05.

\section{Main Results}
\label{sec:results}

\begin{table*}[t]
\centering
\footnotesize
\setlength{\tabcolsep}{0pt}
\begin{tabular*}{\textwidth}{@{}l@{\hspace{6pt}\extracolsep{\fill}} l@{\hspace{6pt}\extracolsep{\fill}} c c@{\extracolsep{0pt}\hspace{6pt}} c@{\extracolsep{\fill}} c@{\extracolsep{0pt}\hspace{6pt}} c@{\extracolsep{\fill}} c@{\extracolsep{0pt}\hspace{6pt}} c@{\extracolsep{\fill}} c@{\extracolsep{0pt}\hspace{6pt}} c@{}}
\toprule
\textbf{Model} & \textbf{Benchmark} & \textbf{Full KV} & \multicolumn{2}{c}{\textbf{SnapKV}} & \multicolumn{2}{c}{\textbf{PyramidKV}} & \multicolumn{2}{c}{\textbf{GraphKV}} & \multicolumn{2}{c}{\textbf{Ada-KV}} \\
\cmidrule(lr){4-5} \cmidrule(lr){6-7} \cmidrule(lr){8-9} \cmidrule(lr){10-11}
 &  &  & \textbf{Base} & \textbf{Ours} & \textbf{Base} & \textbf{Ours} & \textbf{Base} & \textbf{Ours} & \textbf{Base} & \textbf{Ours} \\
\midrule
\textbf{Qwen2.5-7B} & LONGCODEU DRA & $64.78$ & $17.27$ & $\mathbf{27.61}^*$ & $8.08$ & $\mathbf{17.58}^*$ & $18.03$ & $\mathbf{30.44}^*$ & $19.72$ & $\mathbf{29.84}^*$ \\
 & BABILong QA2 8K & $50.00$ & $17.00$ & $\mathbf{27.00}^*$ & $8.00$ & $11.00$ & $26.00$ & $31.00$ & $25.00$ & $31.00$ \\
 & MuSiQue & $29.47$ & $22.36$ & $\mathbf{25.28}^*$ & $21.96$ & $\mathbf{24.23}^*$ & $22.88$ & $\mathbf{25.15}^*$ & $23.11$ & $23.94$ \\
\midrule
\textbf{Llama-3.1-8B} & LONGCODEU DRA & $62.57$ & $9.19$ & $\mathbf{19.51}^*$ & $10.24$ & $\mathbf{20.00}^*$ & $15.05$ & $\mathbf{24.17}^*$ & $15.40$ & $23.88$ \\
 & BABILong QA2 8K & $34.00$ & $21.00$ & $24.00$ & $21.00$ & $23.00$ & $24.00$ & $26.00$ & $33.00$ & $31.00$ \\
 & MuSiQue & $33.83$ & $28.17$ & $29.42$ & $27.36$ & $28.29$ & $28.78$ & $29.50$ & $29.89$ & $30.01$ \\
\midrule
\textbf{Qwen2.5-14B} & LONGCODEU DRA & $74.63$ & $21.22$ & $\mathbf{33.16}^*$ & $13.95$ & $\mathbf{31.83}^*$ & $22.07$ & $\mathbf{36.40}^*$ & $21.34$ & $\mathbf{35.73}^*$ \\
 & BABILong QA2 8K & $57.00$ & $17.00$ & $\mathbf{27.00}^*$ & $9.00$ & $\mathbf{16.00}^*$ & $32.00$ & $33.00$ & $30.00$ & $31.00$ \\
 & MuSiQue & $37.16$ & $34.97$ & $34.15$ & $32.65$ & $31.32$ & $35.04$ & $35.53$ & $34.32$ & $35.22$ \\
\bottomrule
\end{tabular*}
\caption{Real code and multi-hop QA scores in percent at per-head KV budget $B=256$ comparing Base against BridgeChain, denoted Ours, for LONGCODEU DRA Identifier F1, BABILong QA2 8K Exact Match, and MuSiQue QA F1. Bold $^*$ marks 95\% CIs above zero.}
\label{tab:real_qa}
\end{table*}

\subsection{Controlled 16K Five-Hop Chain Tracing}
\label{sec:eval_multihop}

In Table~\ref{tab:main_multihop}, BridgeChain raises controlled 16K five-hop entity recall across all three models and four compressors by 9.66 percentage points on average, lifting RULER-VT Shuffled by 14.18 and lowercase Wiki-5Hop 16K by 5.13 percentage points. The recovery magnitude tracks how much evidence the base compressor lost. Under PyramidKV on Qwen2.5-7B with tight deep budgets, recall rebounds by 36.2 percentage points while staying bounded by deep-layer capacity. When the base already retains most evidence, as in Qwen2.5-14B with GraphKV or Ada-KV at 80.4\% to 84.6\%, gains narrow to roughly one percentage point. Full-chain Exact-5 recovers in tandem on Qwen2.5-7B RULER-VT Shuffled, rising from between 2.0\% and 8.0\% to between 42.0\% and 50.0\% across SnapKV, GraphKV, and Ada-KV, with full results in Appendix~\ref{app:exact5} Table~\ref{tab:exact5_full}.

Prefill-only retention analysis on the 100 Qwen2.5-7B RULER-VT Shuffled prompts in Appendix~\ref{app:diagnostics} Table~\ref{tab:bc_retention_recovery} confirms that BridgeChain significantly raises variable coverage and five-hop defining-clause link integrity from Section~\ref{sec:problem} in probed layers, consistent with single-head recovery and cross-head complementarity.

\subsection{Real Long-Text Multi-Hop Reasoning}
\label{sec:eval_qa}

Table~\ref{tab:real_qa} shows that BridgeChain gains concentrate on explicit and compact dependencies. On LONGCODEU DRA, BridgeChain improves all 12 model-compressor pairs, raising identifier F1 by 11.55 percentage points on average across all 53 examples, by 9.05 across the 28 strictly unseen examples, and by 11.94 to 17.88 on Qwen2.5-14B. On BABILong QA2 8K for two-step state tracking, accuracy rises by 4.00 percentage points on average, with the largest gains on the two Qwen2.5 models.

In contrast, on multi-paragraph QA in MuSiQue, BridgeChain brings only a mild improvement on Qwen2.5-7B, with the average F1 gain narrowing to 0.88 percentage points and Qwen2.5-14B remaining near the base. We next examine whether this bottleneck reflects failed support recovery or scattered retained tokens failing to lift answers.

\subsection{Evidence Retention Versus Answer Gains}
\label{sec:eval_retention}

Aligning 160 MuSiQue prompts to per-hop annotations across all KV heads on four criteria from per-hop support coverage to single-head full-chain entity retention in Appendix~\ref{app:musique_audit} Table~\ref{tab:gt_retention} shows that BridgeChain consistently raises all four levels at per-head KV budgets $B=256$ and $B=512$. Yet Appendix~\ref{app:musique_audit} Table~\ref{tab:musique_2x2} shows that over 80\% of prompts with rising support coverage keep unchanged QA F1, and Qwen2.5-14B raises final-hop answer and single-head entity retention significantly without lifting F1. Taken together, these findings show that retaining scattered evidence tokens under tight budgets is insufficient for long-prose multi-paragraph synthesis.

\subsection{Comparison with Lookahead Decoding}
\label{sec:eval_laq}

Beyond static single-pass evictors, Lookahead Q-Cache (LAQ) \citep{wang2025laq} adds decoding steps to generate pseudo queries. We test 8-step LAQ Unified under our $S=4$ and $W=64$ protocol and LAQ Official, which frees 60 extra historical slots. Serial decoding makes LAQ add 5.37 to 11.74 times the cache-preparation latency of BridgeChain, whose median overhead is 25.3 to 45.9 ms. In Table~\ref{tab:main_summary}, BridgeChain beats LAQ Unified by 5.94 points on average across the three multi-hop tasks. Direct paired 95\% CIs against LAQ Official include zero on all three multi-hop tasks, while LAQ Official gains significantly only on single-document Qasper by 8.61 points at 11.54 times the latency, placing BridgeChain on the low-latency multi-hop Pareto frontier in Appendix~\ref{app:alternatives} Figure~\ref{fig:laq_pareto} and Table~\ref{tab:laq_full}.

\subsection{General Long-Context Preservation}
\label{sec:eval_safety}

Across four LongBench general tasks totaling 820 prompts per model in Appendix~\ref{app:safety} Table~\ref{tab:zero_harm}, BridgeChain has zero significant drops across 48 pairs, keeping per-compressor four-task means within $-0.25$ to $+0.64$ and model means within $-0.09$ to $+0.30$ points of Base, as flat trailing attention exits early and gating with soft routing caps average swaps within 13\% of free slots. Across all 108 comparisons over nine benchmarks, zero significant drops occur before or after Benjamini-Hochberg false-discovery-rate correction at 0.05, while 31 of 37 positive gains remain significant after correction.

\subsection{End-to-End Inference System Efficiency}
\label{sec:eval_sys}

On one A100 with Qwen2.5-7B, BridgeChain matches SnapKV per-token decoding latency and concurrent throughput because compacted prompt KV capacity is unchanged. At per-head KV budget $B=512$ with tracing active at $\alpha=1$, added time-to-first-token (TTFT) overhead drops from 7.20\% at 4K to 3.30\% at 16K with 1.01 GiB transient VRAM, and amortizes to 0.96\% with 8.11 GiB transient VRAM on 128K synthetic inputs, closely matching the 8.10 GiB Stage-1 buffer formula. On Qwen2.5-14B with $L_p=12$, overhead drops from 2.81\% at 16K to 1.41\% at 64K with 2.26 to 9.09 GiB transient VRAM, detailed in Appendix~\ref{app:systems} Figure~\ref{fig:systems} and Table~\ref{tab:systems}.

\section{Analysis}
\label{sec:ablations}

\begin{table}[t]
\centering
\scriptsize
\setlength{\tabcolsep}{0pt}
\begin{tabular*}{\columnwidth}{@{}l@{\hspace{4pt}\extracolsep{\fill}} c c c c@{}}
\toprule
\textbf{Lookahead} & \textbf{RULER-VT} & \textbf{LONGCODEU} & \textbf{MuSiQue} & \textbf{Added} \\
 & \textbf{Shuffled} & \textbf{DRA} &  & \textbf{Lat. ms} \\
\midrule
LAQ Unified & $61.2$ & $25.0$ & $26.1$ & $+349.4$ \\
LAQ Official & $76.0$ & $\mathbf{29.7}$ & $\mathbf{28.7}$ & $+323.5$ \\
\textbf{BridgeChain} & $\mathbf{77.2}$ & $27.6$ & $25.3$ & $\mathbf{+45.9}$ \\
\midrule
\textbf{Ablation} &  &  &  & \textbf{Exact-5} \\
\midrule
SnapKV & $54.4$ & $17.4$ & $22.4$ & $4.0$ \\
\textbf{BridgeChain} & $\mathbf{83.2}$ & $27.2$ & $\mathbf{25.3}$ & $\mathbf{46.0}$ \\
No Forward Walk & $43.2$ & $\mathbf{31.1}$ & $23.7$ & $2.0$ \\
No Multi-Hop & $49.8$ & $17.3$ & $22.0$ & $3.0$ \\
No Backward Walk & $66.2$ & $21.5$ & $24.0$ & $15.0$ \\
No Strict Donor & $74.0$ & $26.6$ & $24.6$ & $27.0$ \\
\bottomrule
\end{tabular*}
\caption{Qwen2.5-7B SnapKV lookahead comparisons in percent on the first $n=50$ RULER-VT Shuffled prompts with added latency in ms, top, and component ablations on all $n=100$ prompts, bottom, at $B=256$. Full results are in Appendices~\ref{app:alternatives} and~\ref{app:scaling_sens}.}
\label{tab:main_summary}
\end{table}

\subsection{Component Ablation}
\label{sec:eval_ablation}

Table~\ref{tab:main_summary} and Appendix~\ref{app:scaling_sens} Figure~\ref{fig:ablation} on Qwen2.5-7B SnapKV show bidirectional tracing and strict donor exclusion drive recovery, with BF16 batching drift within 0.6 points on recall and 2.0 on Exact-5 against Tables~\ref{tab:main_multihop} and~\ref{tab:exact5_full}. Hop-1 neighborhood or random swaps reach at most 24.6\% recall on RULER-VT Shuffled, whereas removing forward scanning, multi-hop propagation, backward scanning, or strict donor exclusion cuts recall by 40.0, 33.4, 17.0, and 9.2 points. On LONGCODEU DRA, where callees typically precede call sites, removing backward scanning drops F1 by 5.8 points while disabling forward scanning or gating raises F1 by 3.8 and 5.0 points by focusing quota upstream. Disabling gating or soft routing preserves multi-hop recall, as both curb swaps on general tasks.

\subsection{Heuristic Alternatives}
\label{sec:eval_ortho}

In Appendix~\ref{app:alternatives} Table~\ref{tab:ortho_compact}, widening the trailing window crowds out prefix slots under direct attention, and two-round one-way SnapKV trails BridgeChain across all four benchmarks. Iterative lexical BM25 \citep{robertson2009bm25} scores higher on verbatim RULER-VT Shuffled, yet lags by 9.72 to 11.76 points on LONGCODEU DRA where identifiers recur across unrelated functions, highlighting the limits of one-way and lexical heuristics.

\subsection{Budget, Depth, and Length Generalization}
\label{sec:eval_sens}

Appendix~\ref{app:scaling_sens} Figures~\ref{fig:budget_scaling} and~\ref{fig:p1_sens} show gains peak at per-head KV budgets $B \in \{128, 256\}$ before converging toward Full KV, while hyperparameters remain stable or show smooth multi-hop versus QA trade-offs. Raising the hop cap from 5 to 7 in Table~\ref{tab:gen_ext} keeps 5-hop accuracy intact and adds 18.57 points on unseen 7-hop chains for a 42.57 point gain over SnapKV. At $128\times$ compression on 32K RULER-VT Shuffled in Table~\ref{tab:gen_32k}, BridgeChain lifts mean recall by 31.70 points.

\section{Related Work}
\label{sec:related}

\paragraph{Query-aware static eviction.}
Eviction-based compression hurts multi-hop reasoning \citep{yuan2024kvcomp}. SnapKV \citep{li2024snapkv}, PyramidKV \citep{cai2024pyramidkv}, GraphKV \citep{li2025graphkv}, Ada-KV \citep{feng2024adakv}, HeadKV \citep{fu2025headkv}, CAKE \citep{qin2025cake}, and ChunkKV \citep{liu2025chunkkv} improve allocation, deduplication, and block granularity, yet rely on trailing-window scoring. Related work targets multi-round reuse \citep{li2025scbench}, query-agnostic reconstruction \citep{kim2025kvzip}, accumulated-attention eviction \citep{zhang2023h2o, liu2023scissorhands}, sink slots \citep{xiao2024streamingllm}, and head profiling \citep{ge2024fastgen, xiao2025duoattention}. BridgeChain complements these static evictors via online recovery.

\paragraph{Dynamic reselection methods.}
LAQ \citep{wang2025laq} and EchoKV \citep{zou2026echokv} refine eviction via lookahead decoding or iterative query feedback, while Quest \citep{tang2024quest} and OmniKV \citep{hao2025omnikv} keep a resident full $O(N)$ cache. PRKV \citep{kim2026prkv} runs personalized PageRank on an attention graph, whereas ProofKV \citep{zhang2026proofkv} builds an offline reusable evidence index with a learned scorer and similarly notes high token retention yet low MuSiQue F1 under broken chains. BridgeChain needs neither offline indexing nor trained scorers, reusing causal LSE in one prefill under zero extra forward passes and a fixed $O(B)$ prompt budget.

\paragraph{Inference systems and retrieval heads.}
Paged engines \citep{kwon2023vllm, zheng2024sglang}, dynamic offloading \citep{lee2024infinigen}, streaming kernels \citep{dao2024flashattention2, tillet2019triton}, retrieval-head studies \citep{wu2025retrieval}, and implicit multi-hop analyses \citep{yang2024latent} provide the execution primitives and mechanistic grounding for BridgeChain.

\section{Conclusion}
\label{sec:conclusion}

This paper quantifies multi-hop evidence loss in query-aware KV compression under tight budgets and introduces BridgeChain, which reuses prefill causal LSE for online recovery. Across three models, four compressors, and nine benchmarks, BridgeChain substantially improves five-hop recall and code dependency tracing with zero extra forward passes and a fixed retained-prompt budget. BridgeChain lies on the low-latency Pareto frontier against LAQ, while MuSiQue diagnostics show that keeping scattered support tokens yields limited answer gains on long prose.

\section*{Limitations}

The limitations of BridgeChain lie mainly in the serving premise, the mechanism granularity, and the evaluation scope. First, like existing query-aware prefill compressors, BridgeChain assumes the user question sits at the end of the prompt and does not directly apply to multi-round shared prefix reuse or delayed question arrival \citep{li2025scbench}, where question-free routes such as KVzip \citep{kim2025kvzip} are more suitable. Meanwhile, probed layers still buffer transient prefill tensors that grow linearly with sequence length and model size, adding peak memory pressure on very long contexts and larger models, and the current prototype uses static batching rather than continuous batching. Second, cross-hop tracing relies on contextual entity and identifier associations under fixed local spans, and combines seven scanned core hyperparameters with fixed structural constants in Appendix~\ref{app:setup} Table~\ref{tab:hyperparams}, yielding smaller gains on long-prose multi-paragraph QA than on structured dependency tasks. Finally, evaluation covers three mid-sized models across two open-weight families on English text and Python code, with modest sample sizes on LONGCODEU DRA and BABILong QA2. Extending to larger architectures, YaRN-scaled very-long-context accuracy evaluation \citep{peng2024yarn}, multilingual workloads, and adaptive span selection is left to future work.

\section*{Ethics Statement}

All experiments use publicly available benchmarks and open-weight models under their respective licenses, with no human subjects, manual annotation, or personal data collection. Because KV cache selection and replacement can alter how a model attends to safety constraints or negated instructions, the impact of such eviction on safety-sensitive tasks and refusal behavior warrants further study. The code, locked configurations, and analysis scripts will be released publicly to support reproducibility and independent safety evaluation.

\bibliography{bridgechain}

\appendix
\clearpage
\raggedbottom
\renewcommand{\dbltopfraction}{0.95}
\renewcommand{\topfraction}{0.95}
\renewcommand{\bottomfraction}{0.85}
\renewcommand{\textfraction}{0.04}
\renewcommand{\dblfloatpagefraction}{0.82}
\renewcommand{\floatpagefraction}{0.82}
\setcounter{dbltopnumber}{4}
\setcounter{topnumber}{4}
\setcounter{totalnumber}{6}
\setlength{\abovecaptionskip}{3.5pt}
\setlength{\dblfloatsep}{11pt plus 2pt minus 1pt}
\setlength{\floatsep}{11pt plus 2pt minus 1pt}
\setlength{\dbltextfloatsep}{11pt plus 2pt minus 1pt}
\setlength{\textfloatsep}{11pt plus 2pt minus 1pt}
\makeatletter\setlength{\@fpsep}{11pt}\setlength{\@dblfpsep}{11pt}\makeatother

\noindent\textbf{Appendix overview.} This appendix is organized into ten sections following the narrative order of the main text. Appendix~\ref{app:diagnostics} supplements the multi-granularity cache retention analysis of Sections~\ref{sec:problem} and~\ref{sec:eval_multihop}. Appendix~\ref{app:arch_gate} and Appendix~\ref{app:algo_triton} supplement the method bounds, the replacement monotonicity, the full algorithm, and the fused-kernel details of Section~\ref{sec:method}. Appendix~\ref{app:setup} gives the evaluation setup, the benchmark split, and the locked hyperparameter configuration of Section~\ref{sec:setup}. For the main results, Appendices~\ref{app:exact5} through~\ref{app:systems} correspond to the full-chain exact-match rate, the MuSiQue ground-truth retention analysis, the general-task performance preservation, and the system efficiency of Sections~\ref{sec:eval_multihop}, \ref{sec:eval_retention}, \ref{sec:eval_safety}, and \ref{sec:eval_sys}, respectively. For alternative comparisons and in-depth analysis, Appendix~\ref{app:alternatives} covers the LAQ and heuristic comparisons of Sections~\ref{sec:eval_laq} and \ref{sec:eval_ortho}, and Appendix~\ref{app:scaling_sens} covers the component ablation, the budget and hyperparameter sensitivity, and the chain-depth and length generalization of Sections~\ref{sec:eval_ablation} and \ref{sec:eval_sens}.

\section{Multi-Granularity Cache Retention Analysis}
\label{app:diagnostics}

\paragraph{Four retention criteria and baseline degradation.}
To explain why base compressors retain some variable tokens yet break the chain at decoding time, Table~\ref{tab:strict_retention_audit} reports probed-layer retention on 16K RULER-VT Shuffled prompts under four criteria ordered from loose to strict. These criteria progress from retaining a single subword or the full variable at any position to retaining the left-hand side or both sides of the equals sign within the defining clause. At a per-head budget of $B=256$, partial subwords and cross-hop reoccurrence inflate the loosest criterion, giving GraphKV an apparent 58.88\% all-5-hit rate. Once tightened to Strict Link Integrity, GraphKV drops to 0.09\%, and the four base compressors retain all five hops jointly in only 0.09\% to 6.94\% of heads. Relaxing the budget to $B=512$ raises this metric to between 25.81\% and 51.19\%, showing that direct trailing-window scoring struggles to fully keep downstream assignment links under a tight budget.

\begin{table*}[t]
\centering
\footnotesize
\setlength{\tabcolsep}{0pt}
\begin{tabular*}{\textwidth}{@{}l@{\extracolsep{\fill}} l r r r r r r@{}}
\toprule
\textbf{Retention Criterion} & \textbf{Baseline} & \textbf{Hop 1} & \textbf{Hop 2} & \textbf{Hop 3} & \textbf{Hop 4} & \textbf{Hop 5} & \textbf{All-5 Joint} \\
\midrule
\multicolumn{8}{@{}l}{\textit{16K RULER-VT Shuffled, $B=256$, ordered from loosest to strictest}} \\
\textbf{Loose Single-Subword}  & SnapKV    & 85.25 & 81.62 & 79.81 & 80.66 & 59.12 & 46.97 \\
At least 1 subword             & PyramidKV & 84.16 & 75.28 & 72.47 & 74.25 & 54.22 & 37.81 \\
of any mention                 & GraphKV   & 88.41 & 86.72 & 85.78 & 85.78 & 69.44 & 58.88 \\
                               & Ada-KV    & 80.47 & 76.03 & 74.66 & 75.78 & 57.66 & 49.16 \\
\midrule
\textbf{Any-Mention Exact Var} & SnapKV    & 68.69 & 62.97 & 59.22 & 62.12 & 38.38 & 17.22 \\
All subwords of any            & PyramidKV & 67.06 & 54.44 & 49.75 & 53.41 & 33.53 & 13.00 \\
context mention                & GraphKV   & 48.25 & 37.22 & 34.84 & 37.56 & 25.06 &  4.06 \\
                               & Ada-KV    & 66.06 & 61.78 & 59.34 & 61.84 & 40.91 & 26.56 \\
\midrule
\textbf{Defining-Clause Exact} & SnapKV    & 45.78 & 39.81 & 32.38 & 38.81 & 38.38 &  8.03 \\
All subwords of LHS            & PyramidKV & 43.94 & 33.75 & 25.69 & 33.03 & 33.53 &  2.44 \\
variable name                  & GraphKV   & 23.94 & 21.62 & 16.72 & 20.91 & 25.06 &  0.53 \\
                               & Ada-KV    & 47.34 & 42.03 & 35.72 & 41.78 & 40.91 & 14.69 \\
\midrule
\textbf{Strict Link Integrity} & SnapKV    & 42.84 & 33.50 & 22.78 & 25.78 & 26.41 &  0.50 \\
Full LHS and RHS               & PyramidKV & 41.09 & 27.09 & 18.62 & 23.28 & 22.94 &  1.09 \\
in defining clause             & GraphKV   & 21.12 & 14.66 &  8.97 & 11.69 & 13.12 &  0.09 \\
                               & Ada-KV    & 45.44 & 38.38 & 28.78 & 31.53 & 32.41 &  6.94 \\
\midrule
\multicolumn{8}{@{}l}{\textit{16K RULER-VT Shuffled, $B=512$, relaxed budget reference}} \\
\textbf{Strict Link Integrity} & SnapKV    & 78.22 & 75.34 & 71.59 & 73.28 & 73.31 & 51.19 \\
Full LHS and RHS               & PyramidKV & 76.75 & 72.12 & 66.69 & 68.31 & 68.31 & 42.91 \\
in defining clause             & GraphKV   & 54.00 & 51.47 & 46.69 & 48.22 & 50.66 & 25.81 \\
                               & Ada-KV    & 76.41 & 73.12 & 69.62 & 71.00 & 70.81 & 50.56 \\
\bottomrule
\end{tabular*}
\caption{Probed-layer per-hop and joint all-5-hop KV cache retention in percent on 100 held-out 16K RULER-VT Shuffled prompts for Qwen2.5-7B-Instruct at per-head KV budgets $B=256$ and $B=512$. LHS and RHS denote the left-hand and right-hand sides of each defining clause.}
\label{tab:strict_retention_audit}
\end{table*}

\begin{table*}[t]
\centering
\footnotesize
\setlength{\tabcolsep}{0pt}
\begin{tabular*}{\textwidth}{@{}l@{\extracolsep{\fill}} c c@{\extracolsep{0pt}\hspace{3.5pt}} c@{\extracolsep{\fill}} c@{\extracolsep{0pt}\hspace{3.5pt}} c@{\extracolsep{\fill}} c@{\extracolsep{0pt}\hspace{3.5pt}} c@{\extracolsep{\fill}} c@{\extracolsep{0pt}\hspace{3.5pt}} c@{}}
\toprule
\textbf{Baseline} & \textbf{Swaps} & \multicolumn{2}{c}{\textbf{Loose Single-Subword}} & \multicolumn{2}{c}{\textbf{Any-Mention Exact Var}} & \multicolumn{2}{c}{\textbf{Defining-Clause Exact}} & \multicolumn{2}{c}{\textbf{Strict Link Integrity}} \\
\cmidrule{3-4} \cmidrule{5-6} \cmidrule{7-8} \cmidrule{9-10}
 &  & \textbf{Base} & \textbf{BridgeChain} & \textbf{Base} & \textbf{BridgeChain} & \textbf{Base} & \textbf{BridgeChain} & \textbf{Base} & \textbf{BridgeChain} \\
\midrule
\multicolumn{10}{@{}l}{\textit{16K RULER-VT Shuffled, per-head KV budget $B=256$}} \\
SnapKV & $36.5$ & $46.97$ & $\mathbf{83.72}^*$ & $17.22$ & $\mathbf{33.09}^*$ & $8.03$ & $4.38^\dagger$ & $0.50$ & $\mathbf{2.53}^*$ \\
PyramidKV & $27.9$ & $37.81$ & $\mathbf{74.88}^*$ & $13.00$ & $\mathbf{27.38}^*$ & $2.44$ & $2.41$ & $1.09$ & $1.22$ \\
GraphKV & $37.7$ & $58.88$ & $\mathbf{87.69}^*$ & $4.06$ & $\mathbf{31.84}^*$ & $0.53$ & $\mathbf{2.56}^*$ & $0.09$ & $\mathbf{1.16}^*$ \\
Ada-KV & $28.1$ & $49.16$ & $\mathbf{75.41}^*$ & $26.56$ & $\mathbf{35.19}^*$ & $14.69$ & $11.19^\dagger$ & $6.94$ & $\mathbf{9.78}^*$ \\
\midrule
\multicolumn{10}{@{}l}{\textit{16K RULER-VT Shuffled, per-head KV budget $B=512$}} \\
SnapKV & $24.0$ & $80.78$ & $\mathbf{94.00}^*$ & $70.78$ & $\mathbf{79.75}^*$ & $56.16$ & $\mathbf{59.16}^*$ & $51.19$ & $\mathbf{58.25}^*$ \\
PyramidKV & $24.1$ & $78.84$ & $\mathbf{91.84}^*$ & $65.84$ & $\mathbf{76.97}^*$ & $50.91$ & $\mathbf{53.72}^*$ & $42.91$ & $\mathbf{52.53}^*$ \\
GraphKV & $28.5$ & $78.50$ & $\mathbf{94.38}^*$ & $49.22$ & $\mathbf{66.53}^*$ & $31.00$ & $\mathbf{35.53}^*$ & $25.81$ & $\mathbf{34.16}^*$ \\
Ada-KV & $21.3$ & $79.00$ & $\mathbf{90.38}^*$ & $68.03$ & $\mathbf{77.25}^*$ & $55.34$ & $\mathbf{57.22}^*$ & $50.56$ & $\mathbf{56.28}^*$ \\
\bottomrule
\end{tabular*}
\caption{Prefill-only paired Base versus BridgeChain probed-layer all-5-hop joint retention in percent across all four criteria from Table~\ref{tab:strict_retention_audit} on Qwen2.5-7B-Instruct over 100 held-out 16K RULER-VT Shuffled prompts. Bold $^*$ and $\dagger$ mark paired bootstrap 95\% CIs above and below zero.}
\label{tab:bc_retention_recovery}
\end{table*}

\paragraph{Retention recovery and cross-head complementarity after BridgeChain.}
Table~\ref{tab:bc_retention_recovery} pairs the probed-layer five-hop joint retention before and after integrating BridgeChain on the same prefill cache. Under the relaxed budget $B=512$, all four compressors improve significantly across all four criteria, with five-hop Strict Link Integrity rising by 5.72 to 9.62 percentage points. Under the tight budget $B=256$, the first two variable-coverage criteria and Strict Link Integrity improve overall. Only the third criterion, the defining-clause left-hand variable, dips slightly on two configurations because the limited quota reassigns one-sided variable slots to missing downstream two-sided links. Comparing against the decoding results of the same samples in Section~\ref{sec:eval_multihop}, among the 50 examples where GraphKV answers Exact-5, 40 have no single probed-layer head keeping all five hops under Strict Link Integrity on its own. Under a tight budget, no single head needs to assemble the whole chain, and cross-hop complementarity across multiple attention heads suffices for full-chain reasoning.

\section{BridgeChain Method Bounds and Replacement Properties}
\label{app:arch_gate}

\paragraph{Boundary handling and adaptive scaling details.}
To make a single set of gating and routing rules robust across different input lengths, model depths, and heterogeneous head budgets without per-task tuning, this section supplements three boundary-handling details not expanded in the main text. First, BridgeChain computes the effective anchor interval $[a_{\text{lo}}, a_{\text{hi}})$ as $a_{\text{lo}} = \min(N_{\text{ctx}}, \max(S, \min(64, \max(S, \lfloor N / 8 \rfloor))))$ and $a_{\text{hi}} = \max(a_{\text{lo}}, N_{\text{ctx}} - 24)$, which equals $[64, N - W - 24)$ on standard long prompts. When $a_{\text{hi}} - a_{\text{lo}} < 64$ on short prompts, BridgeChain falls back directly to $[S, N_{\text{ctx}})$, adapts the non-maximum-suppression spacing to $d_{\text{eff}} = \min(d_{\text{nms}}, \max(12, \lfloor N / 20 \rfloor))$, and shrinks the exclusion radius to $r_{\text{excl}}^{\text{eff}} = \min(r_{\text{excl}}, \max(12, \lfloor N / 16 \rfloor))$. Second, to maintain interior retrieval-layer coverage across model depths, BridgeChain sets $L_p = \min(L, \operatorname{clip}(\operatorname{round}(0.25 L), 8, 12))$ and $k_c = \min(L_p, \max(2, \operatorname{round}(0.25 L_p)))$. The probed-layer set $\mathcal{P}$ is spaced evenly and deduplicated within the proportional depth span $[\delta_{\text{lo}}, \delta_{\text{hi}}] = [0.12, 0.88]$. The backup full-window consensus $s_{1,\text{cons}}(j)$ takes the maximum over key-value heads per probed layer, normalizes by the in-layer peak, and sums across probed layers. Third, to limit disturbance from shallow syntactic heads and extremely narrow heads, two-tier soft routing runs only on the candidate layer-head set $\mathcal{C}$ satisfying $l \ge L_{\min} = \max(2, \operatorname{round}(0.08 L))$ and free slots $U_{l,h} \ge F_{\min} = 24$, with $k_{\max}(l, h) = 0$ outside $\mathcal{C}$. Within $\mathcal{C}$, Stage 4 ranks the top $\max(1, \operatorname{round}(|\mathcal{C}| \cdot f_{\text{top}}))$ layer-heads as primary retrieval heads in descending order of the total mass of $s_1^{(l)}(h, j)$ over $[a_{\text{lo}}, a_{\text{hi}})$.

\paragraph{Budget conservation and replacement monotonicity.}
Stage 4 narrows the evictable donor set to $\mathcal{D}_{l,h} = \mathcal{R}_{l,h} \setminus (\mathcal{F} \cup \Pi)$ and truncates the actual replacement count to $k_{l,h} = \min(k_{\max}(l,h), |\Pi \setminus \mathcal{R}_{l,h}|, |\mathcal{D}_{l,h}|)$. The replaced donor set $\mathcal{E}_{l,h} \subseteq \mathcal{D}_{l,h}$ of $k_{l,h}$ slots satisfies $\mathcal{E}_{l,h} \cap (\mathcal{F} \cup \Pi) = \varnothing$, and the newly introduced token set $\mathcal{A}_{l,h} \subseteq \Pi \setminus \mathcal{R}_{l,h}$ of $k_{l,h}$ tokens is disjoint from $\mathcal{R}_{l,h}$. The post-replacement retained set $\mathcal{R}'_{l,h} = (\mathcal{R}_{l,h} \setminus \mathcal{E}_{l,h}) \cup \mathcal{A}_{l,h}$ therefore conserves the budget $|\mathcal{R}'_{l,h}| = B_{l,h}$ and fully preserves the fixed set $\mathcal{F} \subseteq \mathcal{R}'_{l,h}$. Even if $|\mathcal{D}_{l,h}| < k_{\max}(l,h)$ under an extremely tight budget, the replacement never crosses into protected slots, which guarantees the per-token retention monotonicity $\mathcal{R}_{l,h} \cap \Pi \subseteq \mathcal{R}'_{l,h} \cap \Pi$ and the exact net gain $|\mathcal{R}'_{l,h} \cap \Pi| = |\mathcal{R}_{l,h} \cap \Pi| + k_{l,h}$. This mechanically ensures that the one-to-one replacement both strictly respects the per-head budget cap and never overwrites the recovered chain tokens that the base compressor already retained.

\begin{figure*}[t]
\centering
\includegraphics[width=0.95\textwidth]{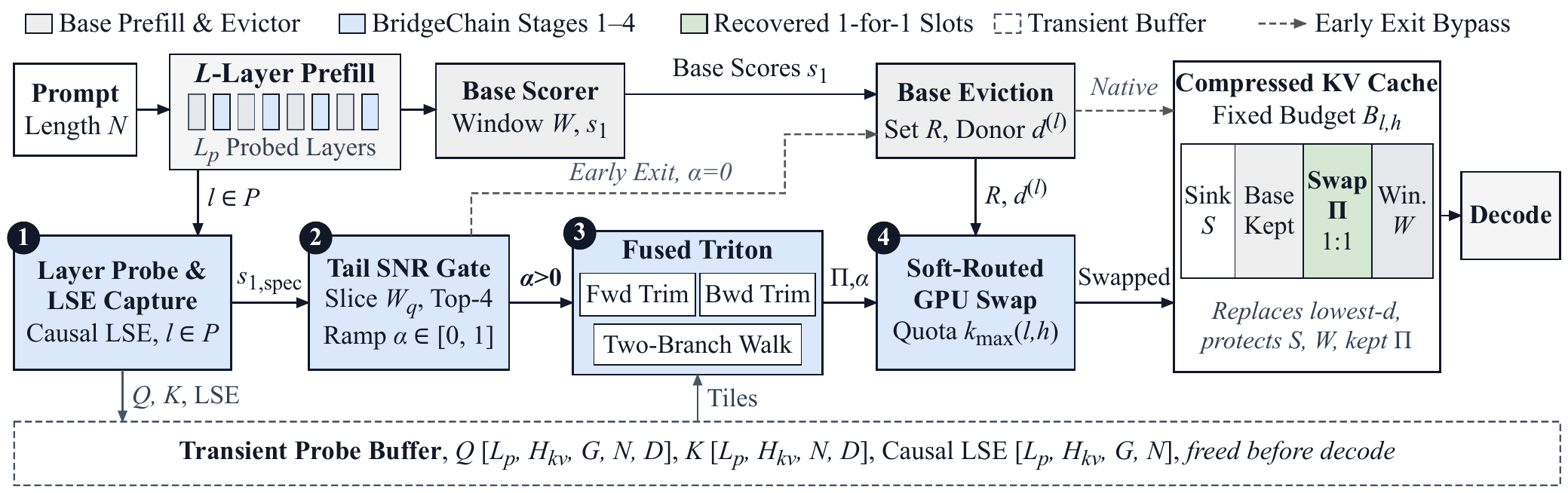}
\caption{System placement and four-stage single-prefill dataflow of BridgeChain alongside existing query-aware KV-cache eviction.}
\label{fig:architecture}
\end{figure*}

\begin{table*}[t]
\centering
\footnotesize
\setlength{\tabcolsep}{0pt}
\begin{tabular*}{\textwidth}{@{}l@{\extracolsep{\fill}} c c c c c c c c@{}}
\toprule
\textbf{Model} & \textbf{Parameters} & \textbf{Layers} & \textbf{Hidden} & \textbf{Query} & \textbf{KV} & \textbf{Head} & \textbf{QKV} & \textbf{BF16 KV} \\
 &  &  & \textbf{Size} & \textbf{Heads} & \textbf{Heads} & \textbf{Dimension} & \textbf{Bias} & \textbf{per Token, KiB} \\
\midrule
Qwen2.5-7B-Instruct & $7.6\text{B}$ & $28$ & $3{,}584$ & $28$ & $4$ & $128$ & Yes & $56$ \\
Meta-Llama-3.1-8B-Instruct & $8.0\text{B}$ & $32$ & $4{,}096$ & $32$ & $8$ & $128$ & No & $128$ \\
Qwen2.5-14B-Instruct & $14.7\text{B}$ & $48$ & $5{,}120$ & $40$ & $8$ & $128$ & Yes & $192$ \\
\bottomrule
\end{tabular*}
\caption{Architectural parameters and per-token BF16 KV-cache footprints in KiB of the three evaluated instruction-tuned language models.}
\label{tab:eval_platform}
\end{table*}

\section{BridgeChain Single-Prefill Fused Algorithm}
\label{app:algo_triton}

\paragraph{System placement and four-stage dataflow.}
Figure~\ref{fig:architecture} shows the system placement of BridgeChain alongside existing query-aware KV compressors and the four-stage single-prefill dataflow. During prefill, ordinary layers compute the trailing-window score as usual, and only the probed layers opportunistically buffer the queries, keys, and causal LSE in Stage 1. Stage 2 evaluates the dominant-peak saliency of the focused trailing window, and if $\alpha=0$, Stage 2 immediately releases the buffers and falls back to the native eviction path. When recovery is triggered, Stage 3 traces bidirectionally inside the fused kernels to assemble the recovered sequence and releases the probed-layer buffers right away. Finally, Stage 4 replaces the low-score donor slots within the existing per-head budget, corresponding one-to-one to the stages of Section~\ref{sec:method}.

\begin{algorithm*}[t]
\caption{BridgeChain Single-Prefill Multi-Hop Evidence Recovery}
\label{alg:bridgechain}
\footnotesize
\begin{algorithmic}[1]
\Require Prompt hidden states, probed layer set $\mathcal{P}$, head budgets $B_{l,h}$
\Ensure Compacted KV cache matching base persistent prompt KV budget
\For{each layer $l \in \{0, \dots, L-1\}$ during single prefill}
  \State Compute window importance $s_1^{(l)}$ from trailing $W$ queries on GPU
  \If{$l \in \mathcal{P}$}
    \State Run streaming attention returning LSE, store $(Q^{(l)}, K^{(l)}, \operatorname{LSE}^{(l)})$
    \State Compute focused tail specificity $s_{1,\text{spec}}^{(l)}$ over last $W_q$ queries
  \EndIf
\EndFor
\State Aggregate Top-$k_c$ probed layers into $\bar{s}_{1,\text{spec}}$, mask Top-$K_{\text{excl}}$ peaks for $\bar{b}_{\text{bg}}$
\State Compute $\operatorname{SNR}_1$ and scaling factor $\alpha$ via Eq.~\eqref{eq:snr_gate}
\If{$\alpha = 0$}
  \State Free $(Q^{(l)}, K^{(l)}, \operatorname{LSE}^{(l)}, s_{1,\text{spec}}^{(l)})$ and apply native base eviction
  \State \Return native compressed KV cache \Comment{Fast exit}
\EndIf
\State Pick up to $3$ anchors from $\bar{s}_{1,\text{spec}}$ and $1$ fallback from $s_{1,\text{cons}}$
\State Initialize global visited mask $V_{\text{glob}} \leftarrow \mathbf{0}$
\For{each unvisited anchor $a_{\text{start}}$ with $V_{\text{glob}}[a_{\text{start}}] = 0$}
  \State Mask $a_{\text{start}} \pm d_{\text{eff}}$ into $V_{\text{anc}} \leftarrow V_{\text{glob}}$, score Hop-2 $\overline{\operatorname{spec}}_{\text{trim}}$ outside $V_{\text{anc}}$, pick $K_{\text{h2}}$ peaks above $\tau_2$
  \State Skip anchor if no Hop-2 peak exists, otherwise spawn up to $b_w$ branches, initializing each $V_b \leftarrow V_{\text{anc}}$ and masking its Hop-2 peak $p_2 \pm d_{\text{eff}}$ into $V_b$
  \For{active branches $b$ and hops $m = 3, \dots, T_{\max}$}
    \State Compute fused Triton split totals and Top-3 blocks, merge into joint $F_{\text{tail}}^{(l)}$ via Eq.~\eqref{eq:l2_fanout}
    \State Score $\overline{\operatorname{spec}}_{\text{trim}}(j)$ outside $V_b$ via Eq.~\eqref{eq:edge_spec}, greedily extend if peak $> \tau_m$ and mask new peak $\pm d_{\text{eff}}$ into $V_b$
  \EndFor
  \State Select best rollout $(C^*, V_{\text{best}})$ via Eq.~\eqref{eq:chain_score}, if $|C^*| = 2$ rank remaining Hop-2 peaks with mild late-position weighting $0.85 + 0.30\,\frac{p_2}{N_{\text{ctx}}}$ and append up to $K_{\text{h2}}-1$ peaks to $C^*$ without altering $\operatorname{Score}(C^*)$, masking them into $V_{\text{best}}$
  \State Update $V_{\text{glob}} \leftarrow V_{\text{glob}} \lor V_{\text{best}}$
\EndFor
\State Keep top chain and at most one secondary chain with $|C| \ge 2$ and $\operatorname{Score}(C_2) \ge \eta_2 \operatorname{Score}(C_1)$ up to $C_{\max}=2$, emit chain-ordered sequence $\Pi$ placing all hop cores before outer rings within each chain
\State Free all probed $(Q^{(l)}, K^{(l)}, \operatorname{LSE}^{(l)}, s_{1,\text{spec}}^{(l)})$ buffers immediately
\State Build native baseline keep sets $\mathcal{R}_{l,h}$ and aligned donor scores $d^{(l)}$ across all layers
\For{all layers $l$ and KV heads $h$}
  \State Compute soft two-tier and tight-budget quota $k_{\max}(l, h)$ via Eq.~\eqref{eq:head_quota}
  \State Set $\mathcal{D}_{l,h} \leftarrow \mathcal{R}_{l,h} \setminus (\mathcal{F} \cup \Pi)$ and $k_{l,h} \leftarrow \min(k_{\max}(l, h), |\Pi \setminus \mathcal{R}_{l,h}|, |\mathcal{D}_{l,h}|)$, stable-sort $\mathcal{D}_{l,h}$ by $(d^{(l)}, \text{idx})$, replace lowest-$k_{l,h}$ donors with top-$k_{l,h}$ missing from $\Pi$
\EndFor
\State Compact per-layer KV caches via final indices and free full prefix KV
\State \Return compacted KV cache
\end{algorithmic}
\end{algorithm*}

\paragraph{Full single-prefill algorithm.}
Algorithm~\ref{alg:bridgechain} gives the complete execution flow of the four stages within a single prefill. In terms of the prefill interface, all base compressors and BridgeChain run on the PyTorch streaming SDPA backend compatible with FlashAttention. The probed-layer set $\mathcal{P}$ calls the streaming forward path returning the natural-log row normalization constant $\operatorname{LSE}$, reusing the standard scaling factor $1/\sqrt{D}$, rotary position encoding, and causal mask. Evidence recovery thus completes online without modifying the single-prefill interface or adding an extra model forward pass.

\begin{table*}[t]
\centering
\footnotesize
\setlength{\tabcolsep}{0pt}
\begin{tabular*}{\textwidth}{@{}l@{\extracolsep{\fill}} l l r c c l@{}}
\toprule
\textbf{Suite} & \textbf{Benchmark} & \textbf{Task Structure} & \textbf{Mean} & \textbf{Held-Out $n$} & \textbf{Max} & \textbf{Primary Metric} \\
 &  &  & \textbf{Tokens} & \textbf{per Model} & \textbf{Decode} &  \\
\midrule
\textbf{Controlled} & RULER-VT Shuffled & Shuffled 5-hop bidirectional jumps & $16{,}218$ & $100$ & $128$ & Recall, Exact-5 \\
\textbf{16K 5-Hop} & Wiki-5Hop 16K & Shuffled natural chain in Wikipedia & $16{,}089$ & $100$ & $128$ & Recall, Exact-5 \\
\midrule
\textbf{Code and QA} & LONGCODEU DRA & Repo code dependency tracing & $12{,}780$ & $53$ & $128$ & Identifier F1 \\
 & BABILong QA2 8K & Two-fact state tracking in books & $7{,}602$ & $100$ & $24$ & Exact Match \\
 & MuSiQue & 2 to 4 hop Wikipedia QA & $16{,}407$ & $160$ & $32$ & Official QA F1 \\
\midrule
\textbf{General Tasks} & Qasper & Single-document paper QA & $5{,}151$ & $160$ & $128$ & Official QA F1 \\
 & NarrativeQA & Long-story book and script QA & $24{,}747$ & $160$ & $128$ & Official QA F1 \\
 & LCC & Repository-level code completion & $3{,}192$ & $460$ & $64$ & Code Edit Similarity \\
 & GovReport & Government report summarization & $11{,}838$ & $40$ & $512$ & ROUGE-L F1 \\
\bottomrule
\end{tabular*}
\caption{Characteristics, sample sizes per model, generation limits, and evaluation metrics of the 9 shared benchmarks across three suites. Mean Tokens reports mean prompt length under the Qwen2.5 tokenizer.}
\label{tab:eval_workloads}
\end{table*}

\paragraph{On-chip block trimming and kernel fusion.}
The four fused Triton kernels compute tiled dot products in on-chip registers, subtract $\operatorname{LSE}$, and exponentiate to recover attention probabilities by Eq.~\eqref{eq:exact_probs}. Without writing intermediate attention matrices to global memory, the kernels accumulate block second-order mass per split and track the top $K_{\text{trim}}=3$ blocks before cross-split global merging into Eq.~\eqref{eq:l2_fanout}. Since the exclusion-band width $2 r_{\text{excl}} = 128$ exceeds the block length $B_{\text{blk}} = 48$, the forward and backward effective blocks do not overlap, and BridgeChain only needs to aggregate the bidirectional total mass and subtract the globally largest 3 blocks to exactly compute the tail background fan-out $F_{\text{tail}}^{(l)}$.

\begin{table*}[t]
\centering
\footnotesize
\setlength{\tabcolsep}{2.4pt}
\begin{tabularx}{\textwidth}{@{}l c >{\raggedright\arraybackslash}X @{\hspace{6pt}} l c >{\raggedright\arraybackslash}X@{}}
\toprule
\textbf{Parameter} & \textbf{Value} & \textbf{Role} & \textbf{Parameter} & \textbf{Value} & \textbf{Role} \\
\midrule
\multicolumn{6}{@{}l}{\textit{Tier 1, Inherited Base-Compressor Protocol Constants, Fixed Across All Baselines}} \\
Window $W$, Pool $k$ & $64, 5$ & Inherited SnapKV window and avg pool & Protected sinks $S$ & $4$ & Inherited StreamingLLM sink slots \\
\midrule
\multicolumn{6}{@{}l}{\textit{Tier 2, Seven Scanned Core Hyperparameters, Verified in Fig.~\ref{fig:p1_sens} and Table~\ref{tab:gen_ext}}} \\
Probed layers $L_p$ & $0.25L$ & Clamped to $[8, 12]$, $8$ on 7B and 8B, $12$ on 14B, Fig.~\ref{fig:p1_sens} & Query tail $W_q$ & $18$ & Focused anchor slice, Fig.~\ref{fig:p1_sens} \\
SNR ramp $[\theta_{\text{lo}}, \theta_{\text{hi}}]$ & $[4.5, 11.0]$ & Relative gate ramp, Fig.~\ref{fig:p1_sens} & Block trim $K_{\text{trim}}$ & $3$ & Top-3 block trim, Fig.~\ref{fig:p1_sens} \\
Swap cap $M_{\max}$ & $56$ & Top-tier slot cap, Fig.~\ref{fig:p1_sens} & Routing floor $f_{\text{floor}}$ & $0.50$ & Lower-tier head weight, Fig.~\ref{fig:p1_sens} \\
Max hops $T_{\max}$ & $5$ & Depth cap, Table~\ref{tab:gen_ext} &  &  &  \\
\midrule
\multicolumn{6}{@{}l}{\textit{Tier 3, Fixed Structural Constants and Constraints, Locked Without Per-Model or Per-Task Retuning}} \\
Depth span $[\delta_{\text{lo}}, \delta_{\text{hi}}]$ & $[0.12, 0.88]$ & Interior probed depth range & Block length $B_{\text{blk}}$ & $48$ & Non-overlapping block size \\
Fraction cap $\rho_{\max}$ & $0.30$ & Free-slot cap, $0.40$ only at $M_{\max}=72$ & Top-tier share $f_{\text{top}}$ & $0.50$ & Primary retrieval head fraction \\
Hop-2 floor $\tau_2$, $\Delta\tau$ & $0.50, +0.05$ & Progressive edge-score threshold & Hop decay $\gamma$, $\beta_{\text{len}}$ & $0.85, 0.50$ & Path decay and length norm \\
Layer consensus $k_c$ & $0.25L_p$ & Rounded $\ge 2$ Top-$k_c$ mean, $2$ on 7B and 8B, $3$ on 14B & Anchor margins & $64, 24$ & Prefix and trailing boundary margins \\
Peak exclusion $K_{\text{excl}}$ & $4$ & Masked peaks in SNR background pool & Floor $c_{\min}$, $K_{\text{bg}}$ & $0.06, 16$ & Noise floor and background count \\
NMS $d_{\text{nms}}$, $A_{\max}$ & $48, 4$ & Spacing, 3 spec and 1 fallback & IPR smooth $\varepsilon$ & $0.25$ & Denominator smoothing constant \\
Radii $r_{\text{span}}, r_{\text{excl}}$ & $12, 64$ & Bridge span and exclusion band & Branch $b_w$, $K_{\text{h2}}$ & $2, 4$ & Beam width and 2-hop states \\
Max chains $C_{\max}, \eta_2$ & $2, 0.70$ & Kept chains and secondary floor & Ring radii $r_{\text{core}}, r_{\text{ring}}$ & $2, 5$ & Core-first inner and outer rings \\
Swap bounds $L_{\min}, F_{\min}$ & $0.08L, 24$ & Early skip $\max(2,\operatorname{round}(0.08L))$ and min free slots & Narrow-head factor & Eq.~\eqref{eq:head_quota} & Linear $\phi_{l,h}=\min(1,U_{l,h}/\bar{U})$ \\
Donor pool $\mathcal{D}_{l,h}$ & $\mathcal{R}\!\setminus\!(\mathcal{F}\!\cup\!\Pi)$ & Excludes fixed slots and retained $\Pi$ tokens & Evictable clamp & $|\mathcal{D}_{l,h}|$ & Caps $k_{l,h}$ at $|\mathcal{D}_{l,h}|$ for strict monotonicity \\
\bottomrule
\end{tabularx}
\caption{Three-tier specification of all locked parameters used in BridgeChain across Qwen2.5-7B-Instruct, Meta-Llama-3.1-8B-Instruct, and Qwen2.5-14B-Instruct, separating inherited base-compressor constants, seven scanned core hyperparameters, and fixed structural constants.}
\label{tab:hyperparams}
\end{table*}

\section{Evaluation Setup and Hyperparameter Configuration}
\label{app:setup}

\paragraph{Evaluated models and base-compressor implementation.}
Table~\ref{tab:eval_platform} lists the layer count, grouped-query attention head configuration, and per-token BF16 KV-cache footprint of the three instruction-tuned models, spanning two model families with parameter counts from 7.6 to 14.7 billion, key-value heads from 4 to 8, and per-token cache cost from 56 KiB to 192 KiB. To isolate eviction policies under identical streaming SDPA kernels, BF16 precision, and slot budgets rather than comparing across disparate repositories, we re-implement SnapKV, PyramidKV, GraphKV, and Ada-KV in a unified PyTorch streaming framework following their published selection rules, with trailing observation window $W=64$, average-pooling kernel width $k=5$, and $S=4$ leading sink slots at per-head KV budget $B=256$, and evaluate each BridgeChain variant directly against its matched Base implementation. PyramidKV allocates layer budgets linearly across depth with shallow-to-mean expansion factor $\beta=1.5$, Ada-KV allocates per-head budgets via layer-wide top-$K$ scoring while guaranteeing at least 8 free slots per head, and GraphKV applies multiplicative decay-signal propagation with key cosine threshold $\tau_{\text{sim}}=0.50$ and decay factor $0.50$. SnapKV, PyramidKV, and Ada-KV order donor slots by the static window score, whereas GraphKV assigns a reverse protection rank from the order of iterative deduplication selection.

\paragraph{Benchmark split and scoring details.}
Table~\ref{tab:eval_workloads} summarizes the mean token length, per-model sample size, maximum decoding steps, and primary metric of the 9 benchmarks across three suites covering controlled 16K five-hop, real code and multi-hop QA, and general long-context tasks. In the first suite, RULER-VT Shuffled uses a 100-example held-out set generated from seeds 5000 to 5099, whose first 50 prompts from seeds 5000 to 5049 form the shared $n=50$ evaluation subset for lookahead, heuristic, budget-scaling, and sensitivity analyses, while Wiki-5Hop 16K uses 100 independent prompts from seeds 7000 to 7099 embedding 5 shuffled lowercase natural referential sentences into 16K Wikipedia text. Both benchmarks evaluate entity recall and Exact-5 via case-insensitive word-boundary matching without enforcing entity order or penalizing extra text. In the second suite, LONGCODEU DRA is shuffled with seed 2026 and filtered to samples with 10,000 to 115,000 characters, 4,000 to 24,000 tokens, and at least 2 callee dependencies, yielding 53 examples. Among these 53 examples, 25 served for diagnostic inspection during mechanism design and 28 remained strictly unseen until final frozen evaluation. On those 28 unseen examples, BridgeChain still improves all 12 model-compressor pairs by 9.05 percentage points on average, namely 5.76 on Qwen2.5-7B, 8.75 on Llama-3.1-8B, and 12.64 on Qwen2.5-14B. A short reminder is appended when the tail lacks instructions, and the primary metric, identifier F1, computes recall by boundary-regex matching the ground-truth function names and precision from explicit \texttt{def} declarations, falling back to recall when no declaration exists. BABILong QA2 8K uses 100 examples with official exact-match scoring, while MuSiQue is taken from the LongBench subset, splitting a 40-example disjoint development set with seed 42 and evaluating the remaining 160 held-out examples under LongBench QA F1. The third suite covers Qasper, NarrativeQA, LCC, and GovReport from LongBench, likewise drawing a 40-example disjoint development set with seed 42 and evaluating the remainder, with GovReport keeping the first 40 held-out examples to bound the 512-step decoding cost. Following LongBench conventions, QA F1 scores the first non-empty output line after SQuAD normalization, LCC computes \texttt{SequenceMatcher} edit similarity on the first non-blank non-comment code line, and GovReport computes normalized token-level ROUGE-L F1.

\paragraph{Tiered hyperparameter configuration.}
Table~\ref{tab:hyperparams} divides all locked BridgeChain parameters into three tiers. The first tier holds common window and sink-slot constants inherited from the base compressors, and the second tier holds strictly the seven core hyperparameters verified by the sensitivity and chain-depth extrapolation experiments of Section~\ref{sec:eval_sens}. The third tier holds structural bounds fixed uniformly across models and tasks without per-model or per-task tuning.

\paragraph{Artifacts, computational budget, and AI assistance.}
All benchmarks are in English, with LONGCODEU DRA and LCC containing Python code. Qwen2.5 models use Apache 2.0, Meta-Llama-3.1-8B-Instruct uses the Llama 3.1 Community License, RULER, BABILong, and LONGCODEU use Apache 2.0, LongBench uses MIT, MuSiQue uses CC BY 4.0, and Wiki-5Hop 16K derives from English Wikipedia under CC BY-SA 4.0, all used strictly for academic research consistent with intended use. Experiments run inference only on a single A100-SXM4-80GB GPU, totaling 20.3 logged GPU-hours across frozen evaluations, namely 3.82 for Qwen2.5-7B, 4.41 for Llama-3.1-8B, 7.86 for Qwen2.5-14B, and 4.20 for ablations and diagnostics, plus about 5 GPU-hours for profiling and sweeps. AI assistants were used only for coding support and English polishing, and the authors authored and verified all ideas, code, experiments, and claims.

\begin{table*}[t]
\centering
\footnotesize
\setlength{\tabcolsep}{0pt}
\begin{tabular*}{\textwidth}{@{}l@{\hspace{6pt}\extracolsep{\fill}} l@{\hspace{6pt}\extracolsep{\fill}} c c@{\extracolsep{0pt}\hspace{6pt}} c@{\extracolsep{\fill}} c@{\extracolsep{0pt}\hspace{6pt}} c@{\extracolsep{\fill}} c@{\extracolsep{0pt}\hspace{6pt}} c@{\extracolsep{\fill}} c@{\extracolsep{0pt}\hspace{6pt}} c@{}}
\toprule
\textbf{Model} & \textbf{Benchmark} & \textbf{Full KV} & \multicolumn{2}{c}{\textbf{SnapKV}} & \multicolumn{2}{c}{\textbf{PyramidKV}} & \multicolumn{2}{c}{\textbf{GraphKV}} & \multicolumn{2}{c}{\textbf{Ada-KV}} \\
\cmidrule(lr){4-5} \cmidrule(lr){6-7} \cmidrule(lr){8-9} \cmidrule(lr){10-11}
 &  &  & \textbf{Base} & \textbf{Ours} & \textbf{Base} & \textbf{Ours} & \textbf{Base} & \textbf{Ours} & \textbf{Base} & \textbf{Ours} \\
\midrule
\textbf{Qwen2.5-7B} & RULER-VT Shuffled & $84.0$ & $6.0$ & $\mathbf{45.0}^*$ & $0.0$ & $\mathbf{15.0}^*$ & $8.0$ & $\mathbf{50.0}^*$ & $2.0$ & $\mathbf{42.0}^*$ \\
 & Wiki-5Hop 16K & $27.0$ & $4.0$ & $6.0$ & $1.0$ & $2.0$ & $7.0$ & $15.0$ & $5.0$ & $6.0$ \\
\midrule
\textbf{Llama-3.1-8B} & RULER-VT Shuffled & $75.0$ & $23.0$ & $\mathbf{48.0}^*$ & $24.0$ & $\mathbf{44.0}^*$ & $33.0$ & $\mathbf{54.0}^*$ & $16.0$ & $\mathbf{49.0}^*$ \\
 & Wiki-5Hop 16K & $71.0$ & $26.0$ & $\mathbf{42.0}^*$ & $26.0$ & $37.0$ & $31.0$ & $\mathbf{46.0}^*$ & $38.0$ & $45.0$ \\
\midrule
\textbf{Qwen2.5-14B} & RULER-VT Shuffled & $84.0$ & $32.0$ & $38.0$ & $11.0$ & $19.0$ & $35.0$ & $33.0$ & $35.0$ & $39.0$ \\
 & Wiki-5Hop 16K & $52.0$ & $25.0$ & $24.0$ & $7.0$ & $6.0$ & $36.0$ & $38.0$ & $26.0$ & $36.0$ \\
\bottomrule
\end{tabular*}
\caption{Complete 24-cell full-chain Exact-5 accuracy in percent at per-head KV budget $B=256$ corresponding to Table~\ref{tab:main_multihop}, comparing Base against BridgeChain, denoted Ours. Bold $^*$ marks Holm-adjusted exact two-sided McNemar $p < 0.05$ across the four base compressors per model-task pair.}
\label{tab:exact5_full}
\end{table*}

\begin{table*}[t]
\centering
\footnotesize
\setlength{\tabcolsep}{0pt}
\begin{tabular*}{\textwidth}{@{}l@{\extracolsep{\fill}} l c@{\extracolsep{0pt}\hspace{2.5pt}} c@{\extracolsep{\fill}} c@{\extracolsep{0pt}\hspace{2.5pt}} c@{\extracolsep{\fill}} c@{\extracolsep{0pt}\hspace{2.5pt}} c@{\extracolsep{\fill}} c@{\extracolsep{0pt}\hspace{2.5pt}} c@{}}
\toprule
\textbf{Model} & \textbf{Ground-Truth Metric} & \multicolumn{2}{c}{\textbf{SnapKV}} & \multicolumn{2}{c}{\textbf{PyramidKV}} & \multicolumn{2}{c}{\textbf{GraphKV}} & \multicolumn{2}{c}{\textbf{Ada-KV}} \\
\cmidrule(lr){3-4} \cmidrule(lr){5-6} \cmidrule(lr){7-8} \cmidrule(lr){9-10}
 &  & \textbf{Base} & \textbf{BridgeChain} & \textbf{Base} & \textbf{BridgeChain} & \textbf{Base} & \textbf{BridgeChain} & \textbf{Base} & \textbf{BridgeChain} \\
\midrule
\textbf{Qwen2.5-7B} & All-Hop Support & $56.07$ & $\mathbf{64.49}^*$ & $52.16$ & $\mathbf{62.04}^*$ & $80.01$ & $\mathbf{83.45}^*$ & $52.73$ & $\mathbf{60.74}^*$ \\
112 KV heads & Bridge-Token Hit & $27.72$ & $\mathbf{32.38}^*$ & $24.80$ & $\mathbf{29.23}^*$ & $31.88$ & $\mathbf{36.35}^*$ & $27.86$ & $\mathbf{31.89}^*$ \\
 & Answer-Token Hit & $11.46$ & $\mathbf{14.14}^*$ & $9.33$ & $\mathbf{12.20}^*$ & $18.05$ & $20.30$ & $12.01$ & $\mathbf{14.25}^*$ \\
 & All-Hop Entity Hit & $4.41$ & $5.13$ & $2.67$ & $3.45$ & $6.32$ & $7.14$ & $5.48$ & $6.14$ \\
\midrule
\textbf{Llama-3.1-8B} & All-Hop Support & $62.09$ & $\mathbf{69.36}^*$ & $59.24$ & $\mathbf{67.46}^*$ & $89.12$ & $\mathbf{90.34}^*$ & $52.96$ & $\mathbf{59.56}^*$ \\
256 KV heads & Bridge-Token Hit & $30.00$ & $\mathbf{36.00}^*$ & $28.64$ & $\mathbf{33.78}^*$ & $34.81$ & $\mathbf{40.52}^*$ & $29.31$ & $\mathbf{33.21}^*$ \\
 & Answer-Token Hit & $13.56$ & $\mathbf{16.83}^*$ & $12.48$ & $\mathbf{15.66}^*$ & $20.39$ & $22.63$ & $14.43$ & $\mathbf{17.18}^*$ \\
 & All-Hop Entity Hit & $5.85$ & $\mathbf{7.34}^*$ & $5.04$ & $\mathbf{6.43}^*$ & $8.54$ & $\mathbf{10.26}^*$ & $8.08$ & $\mathbf{9.26}^*$ \\
\midrule
\textbf{Qwen2.5-14B} & All-Hop Support & $56.07$ & $\mathbf{65.15}^*$ & $53.82$ & $\mathbf{63.44}^*$ & $82.86$ & $\mathbf{86.42}^*$ & $52.45$ & $\mathbf{60.35}^*$ \\
384 KV heads & Bridge-Token Hit & $25.42$ & $\mathbf{30.01}^*$ & $23.03$ & $\mathbf{27.11}^*$ & $31.22$ & $\mathbf{35.48}^*$ & $25.85$ & $\mathbf{29.50}^*$ \\
 & Answer-Token Hit & $11.09$ & $\mathbf{15.93}^*$ & $9.52$ & $\mathbf{14.17}^*$ & $17.47$ & $\mathbf{21.38}^*$ & $11.89$ & $\mathbf{16.15}^*$ \\
 & All-Hop Entity Hit & $3.68$ & $\mathbf{6.11}^*$ & $2.52$ & $\mathbf{4.81}^*$ & $6.50$ & $\mathbf{8.74}^*$ & $5.13$ & $\mathbf{7.25}^*$ \\
\bottomrule
\end{tabular*}
\caption{External ground-truth KV cache retention in percent on held-out MuSiQue prompts at per-head KV budget $B=256$ across all KV heads. Bold $^*$ marks paired bootstrap 95\% CIs above zero.}
\label{tab:gt_retention}
\end{table*}

\section{Full-Chain Exact-5 Detailed Results}
\label{app:exact5}

\paragraph{Full-chain connectivity recovery analysis.}
Table~\ref{tab:exact5_full} gives the complete full-chain Exact-5 corresponding one-to-one to Table~\ref{tab:main_multihop}, testing end-to-end connectivity across the whole five-hop chain under a tight budget. Comparing the two tables shows that although base compressors can retain some shallow-hop tokens, any missing downstream hop breaks the whole chain. For example, on the most degraded setting of Qwen2.5-7B on RULER-VT Shuffled, Exact-5 across the four base compressors drops to between 0.0\% and 8.0\%, whereas integrating BridgeChain to recover missing hops lifts Exact-5 substantially to between 15.0\% and 50.0\%. Llama-3.1-8B also improves Exact-5 on both five-hop tasks, while Qwen2.5-14B, whose base compressor already retains more complete chains, stays broadly on par, showing that the primary gain of BridgeChain comes from repairing downstream chain breakage under tight budgets.

\begin{table*}[t]
\centering
\footnotesize
\setlength{\tabcolsep}{0pt}
\begin{tabular*}{\textwidth}{@{}l@{\extracolsep{\fill}} c@{\extracolsep{\fill}} c@{\extracolsep{0pt}\hspace{5.5pt}} c@{\hspace{5.5pt}} c@{\hspace{5.5pt}} c@{\hspace{5.5pt}} c@{\extracolsep{\fill}} c@{\extracolsep{0pt}\hspace{5.5pt}} c@{\hspace{5.5pt}} c@{\hspace{5.5pt}} c@{\hspace{5.5pt}} c@{\extracolsep{\fill}} c@{\extracolsep{0pt}\hspace{7pt}} c@{}}
\toprule
\textbf{BridgeChain} & \textbf{Overall} & \multicolumn{5}{c}{\textbf{Support-Up Group}} & \multicolumn{5}{c}{\textbf{No-Up Group}} & \textbf{Group} & \textbf{Diff} \\
\cmidrule(lr){3-7} \cmidrule(lr){8-12}
\textbf{vs.\ Base} & \textbf{$\Delta$F1} & \textbf{$n$} & \textbf{F1 Up} & \textbf{Same} & \textbf{Down} & \textbf{$\Delta$F1} & \textbf{$n$} & \textbf{F1 Up} & \textbf{Same} & \textbf{Down} & \textbf{$\Delta$F1} & \textbf{Diff} & \textbf{95\% CI} \\
\midrule
\multicolumn{14}{@{}l}{\textit{Qwen2.5-7B-Instruct}} \\
SnapKV & $+2.91$ & $82$ & $6$ & $71$ & $5$ & $+3.31$ & $78$ & $6$ & $68$ & $4$ & $+2.50$ & $+0.82$ & $[-4.63, +5.88]$ \\
PyramidKV & $+2.27$ & $75$ & $6$ & $64$ & $5$ & $+2.92$ & $85$ & $4$ & $78$ & $3$ & $+1.70$ & $+1.21$ & $[-3.17, +6.11]$ \\
GraphKV & $+2.28$ & $73$ & $3$ & $69$ & $1$ & $+1.89$ & $87$ & $4$ & $81$ & $2$ & $+2.60$ & $-0.71$ & $[-4.90, +3.05]$ \\
Ada-KV & $+0.83$ & $79$ & $8$ & $66$ & $5$ & $+1.70$ & $81$ & $4$ & $71$ & $6$ & $-0.03$ & $+1.73$ & $[-2.25, +5.78]$ \\
\midrule
\multicolumn{14}{@{}l}{\textit{Meta-Llama-3.1-8B-Instruct}} \\
SnapKV & $+1.25$ & $81$ & $4$ & $75$ & $2$ & $-0.07$ & $79$ & $5$ & $73$ & $1$ & $+2.60$ & $-2.66$ & $[-6.55, +0.31]$ \\
PyramidKV & $+0.93$ & $84$ & $4$ & $75$ & $5$ & $+0.76$ & $76$ & $3$ & $71$ & $2$ & $+1.12$ & $-0.36$ & $[-4.11, +3.33]$ \\
GraphKV & $+0.72$ & $59$ & $3$ & $55$ & $1$ & $+2.36$ & $101$ & $2$ & $96$ & $3$ & $-0.25$ & $\mathbf{+2.61}^*$ & $[+0.16, +5.64]$ \\
Ada-KV & $+0.13$ & $84$ & $2$ & $79$ & $3$ & $+0.44$ & $76$ & $1$ & $74$ & $1$ & $-0.23$ & $+0.67$ & $[-1.36, +2.95]$ \\
\midrule
\multicolumn{14}{@{}l}{\textit{Qwen2.5-14B-Instruct}} \\
SnapKV & $-0.82$ & $68$ & $4$ & $58$ & $6$ & $-0.47$ & $92$ & $1$ & $90$ & $1$ & $-1.08$ & $+0.61$ & $[-2.85, +4.44]$ \\
PyramidKV & $-1.33$ & $71$ & $4$ & $59$ & $8$ & $-2.31$ & $89$ & $1$ & $87$ & $1$ & $-0.55$ & $-1.76$ & $[-5.53, +1.82]$ \\
GraphKV & $+0.49$ & $59$ & $6$ & $51$ & $2$ & $+1.95$ & $101$ & $3$ & $97$ & $1$ & $-0.37$ & $+2.32$ & $[-0.96, +6.31]$ \\
Ada-KV & $+0.90$ & $71$ & $6$ & $64$ & $1$ & $+2.05$ & $89$ & $0$ & $87$ & $2$ & $-0.02$ & $+2.07$ & $[-0.54, +5.49]$ \\
\bottomrule
\end{tabular*}
\caption{Per-prompt BridgeChain minus Base decomposition pairing All-Hop Support gain against QA F1 change in percentage points at per-head KV budget $B=256$ across 160 MuSiQue prompts, matched to Table~\ref{tab:real_qa}. F1 Up, Same, and Down count prompts with increased, unchanged, and decreased QA F1, and Group Diff reports Support-Up minus No-Up mean $\Delta\text{F1}$ using unrounded per-prompt scores.}
\label{tab:musique_2x2}
\end{table*}
\begin{table*}[t]
\centering
\footnotesize
\setlength{\tabcolsep}{0pt}
\begin{tabular*}{\textwidth}{@{}l@{\hspace{6pt}\extracolsep{\fill}} l@{\hspace{6pt}\extracolsep{\fill}} c c@{\extracolsep{0pt}\hspace{6pt}} c@{\extracolsep{\fill}} c@{\extracolsep{0pt}\hspace{6pt}} c@{\extracolsep{\fill}} c@{\extracolsep{0pt}\hspace{6pt}} c@{\extracolsep{\fill}} c@{\extracolsep{0pt}\hspace{6pt}} c@{}}
\toprule
\textbf{Model} & \textbf{Benchmark} & \textbf{Full KV} & \multicolumn{2}{c}{\textbf{SnapKV}} & \multicolumn{2}{c}{\textbf{PyramidKV}} & \multicolumn{2}{c}{\textbf{GraphKV}} & \multicolumn{2}{c}{\textbf{Ada-KV}} \\
\cmidrule(lr){4-5} \cmidrule(lr){6-7} \cmidrule(lr){8-9} \cmidrule(lr){10-11}
 &  &  & \textbf{Base} & \textbf{Ours} & \textbf{Base} & \textbf{Ours} & \textbf{Base} & \textbf{Ours} & \textbf{Base} & \textbf{Ours} \\
\midrule
\textbf{Qwen2.5-7B} & Qasper & $39.00$ & $27.27$ & $28.52$ & $25.46$ & $25.62$ & $26.52$ & $27.50$ & $28.38$ & $28.52$ \\
 & NarrativeQA & $14.81$ & $11.64$ & $11.87$ & $11.98$ & $12.08$ & $12.35$ & $13.17$ & $12.39$ & $12.07$ \\
 & LCC & $24.53$ & $22.57$ & $22.59$ & $21.52$ & $\mathbf{22.46}^*$ & $23.11$ & $23.12$ & $22.55$ & $\mathbf{23.23}^*$ \\
 & GovReport & $20.56$ & $14.44$ & $14.67$ & $14.60$ & $14.29$ & $15.55$ & $15.24$ & $14.62$ & $14.74$ \\
 & \textbf{4-Task Avg.} & $\mathbf{24.72}$ & $18.98$ & $19.41$ & $18.39$ & $18.61$ & $19.38$ & $19.76$ & $19.48$ & $19.64$ \\
\midrule
\textbf{Llama-3.1-8B} & Qasper & $34.14$ & $22.08$ & $23.13$ & $21.14$ & $20.95$ & $23.42$ & $24.49$ & $21.53$ & $22.61$ \\
 & NarrativeQA & $27.93$ & $24.22$ & $23.75$ & $25.29$ & $24.18$ & $21.15$ & $22.74$ & $23.04$ & $23.60$ \\
 & LCC & $47.94$ & $44.50$ & $44.29$ & $44.23$ & $44.45$ & $44.09$ & $44.10$ & $45.57$ & $45.63$ \\
 & GovReport & $21.68$ & $14.88$ & $14.97$ & $14.73$ & $14.82$ & $15.58$ & $15.49$ & $15.07$ & $15.19$ \\
 & \textbf{4-Task Avg.} & $\mathbf{32.92}$ & $26.42$ & $26.54$ & $26.35$ & $26.10$ & $26.06$ & $26.70$ & $26.30$ & $26.76$ \\
\midrule
\textbf{Qwen2.5-14B} & Qasper & $30.13$ & $17.16$ & $16.81$ & $16.70$ & $15.76$ & $18.72$ & $18.45$ & $18.66$ & $17.94$ \\
 & NarrativeQA & $15.26$ & $8.94$ & $\mathbf{9.79}^*$ & $9.50$ & $9.66$ & $10.18$ & $10.02$ & $9.37$ & $9.31$ \\
 & LCC & $45.46$ & $43.59$ & $42.84$ & $42.01$ & $42.69$ & $43.09$ & $42.87$ & $44.13$ & $43.91$ \\
 & GovReport & $19.84$ & $13.88$ & $14.01$ & $13.55$ & $13.62$ & $14.72$ & $14.53$ & $14.38$ & $\mathbf{14.93}^*$ \\
 & \textbf{4-Task Avg.} & $\mathbf{27.67}$ & $20.89$ & $20.86$ & $20.44$ & $20.43$ & $21.68$ & $21.47$ & $21.64$ & $21.52$ \\
\bottomrule
\end{tabular*}
\caption{General long-context scores in percent at per-head KV budget $B=256$ across four LongBench benchmarks totaling 820 held-out prompts per model, comparing Base against BridgeChain, denoted Ours. Bold $^*$ marks paired bootstrap 95\% CIs above zero.}
\label{tab:zero_harm}
\end{table*}

\section{MuSiQue Ground-Truth Retention Analysis}
\label{app:musique_audit}

\paragraph{Four-level external ground-truth retention analysis.}
To check whether the limited MuSiQue answer gain in Table~\ref{tab:real_qa} stems from failed cross-hop retrieval, we align each held-out passage to the official per-hop support annotations. Across all model key-value heads, we track four retention criteria outside the $S=4$ leading sink slots and the $W=64$ trailing observation window, ordered from loose to strict. All-Hop Support measures the share of heads keeping at least one token from the supporting paragraph of every hop. Bridge-Token Hit and Answer-Token Hit measure the share of heads keeping at least one token of an intermediate bridge entity or the final-hop answer, respectively. All-Hop Entity Hit requires a single head to retain at least one entity token from every hop jointly, covering all intermediate bridge entities and the final answer. Samples whose entities cannot be matched literally due to rewriting are excluded from the corresponding entity denominator rather than counted as zero, leaving 160 prompts for All-Hop Support, 158 for Bridge-Token Hit, 136 for Answer-Token Hit, and 135 for All-Hop Entity Hit. Table~\ref{tab:gt_retention} shows that at a per-head budget of $B=256$, BridgeChain improves all 48 full-set comparisons across three models and four base compressors, with 42 statistically significant. Even on Qwen2.5-14B, whose answer F1 stays on par with the base compressor, all four retention metrics rise significantly. For example, last-hop Answer-Token Hit gains 3.91 to 4.84 percentage points, and single-head All-Hop Entity Hit starts between 2.52\% and 6.50\% under the base compressors and reaches between 4.81\% and 8.74\% with BridgeChain. On the deeper 3-to-4-hop subset of 41 prompts on Qwen2.5-7B, Bridge-Token Hit still rises by 5.57 to 6.79 percentage points at $B=256$, whereas final Answer-Token Hit dips by 1.39 to 2.02 percentage points as tight swap quotas prioritize intermediate bridge entities. After relaxing the per-head budget to $B=512$, the four full-set retention metrics of the three models, including the All-Hop Entity Hit of Qwen2.5-7B, all rise further significantly, showing that cross-hop tracing recovers substantial support evidence on long prose.

\paragraph{Per-prompt reconciliation of retention gain and answer accuracy.}
To check at the per-question level whether extra retained evidence converts into answer gains, Table~\ref{tab:musique_2x2} splits the 160 samples paired with Table~\ref{tab:real_qa} into a Support-Up Group and a No-Up Group by whether All-Hop Support rises. Within each group, Table~\ref{tab:musique_2x2} counts questions with rising, unchanged, or dropping answer F1 in the F1 Up, Same, and Down columns, alongside the mean F1 change and the between-group difference Group Diff. Even within the Support-Up Group where cache support coverage rises, 83.1\% to 94.5\% of questions across three models and four compressors keep their answer F1 unchanged. For example, 71 of the 82 questions with rising retention under Qwen2.5-7B SnapKV score the same. In 11 of the 12 configurations the between-group mean-difference 95\% confidence interval contains zero, and only Llama-3.1-8B GraphKV shows a significant positive difference of $+2.61$ percentage points. Combined with the Table~\ref{tab:gt_retention} result that Qwen2.5-14B improves all entity retention metrics without answer F1 growth, this two-step analysis shows that missing support tokens are not the sole bottleneck of long-prose question answering. Single-head all-hop entity coverage remains low at 3.45\% to 10.26\%, and scattered local fragments recovered under a tight budget cannot sustain multi-paragraph semantic synthesis.

\section{General Long-Context Performance Details}
\label{app:safety}

\paragraph{General-task performance preservation analysis.}
Table~\ref{tab:zero_harm} lists the per-task scores and equal-weighted four-task means of the three models on the four general benchmarks Qasper, NarrativeQA, LCC, and GovReport with 820 held-out prompts per model. Across the 12 model-compressor pairs in Table~\ref{tab:zero_harm}, the four-task mean of BridgeChain stays closely aligned with each base compressor, differing by $-0.25$ to $+0.64$ percentage points per pair. Averaged across compressors per model, the difference stays within $-0.09$ to $+0.30$ percentage points, or $-0.14$ to $+0.39$ percentage points when weighted by per-task sample counts across the 820 prompts. Zero statistically significant degradation appears in any of the 48 per-task comparisons or across all 108 comparisons spanning nine benchmarks either before or after Benjamini-Hochberg false-discovery-rate correction at 0.05, while 31 of 37 positive gains remain significant after correction. This stability comes from the relative-background gate exiting early on long-report summarization with flat attention, while gate ramp scaling and two-tier soft routing keep average per-head replacement on each task within 2.22 to 24.45 slots, preventing irrelevant replacements from disturbing the original context representation.

\section{End-to-End System Performance Details}
\label{app:systems}

\begin{figure*}[t]
\centering
\includegraphics[width=0.90\textwidth]{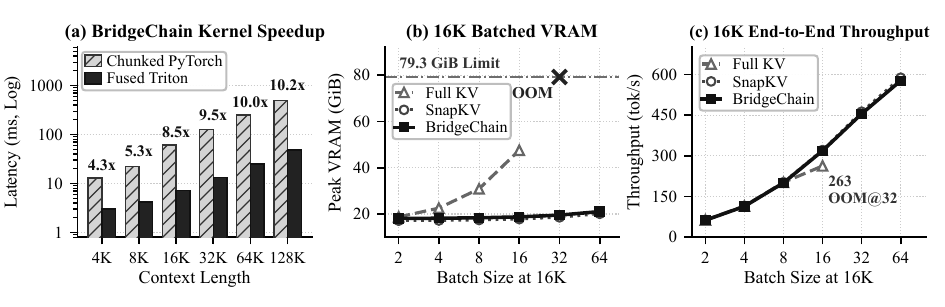}
\caption{End-to-end systems performance on Qwen2.5-7B-Instruct on an A100-80GB GPU. (a) BridgeChain fused Triton versus chunked PyTorch kernel speedup from 4K to 128K. (b) Batched 16K peak VRAM at per-head KV budget $B=256$ across batch sizes 2 to 64. (c) 1,024-step batched end-to-end output throughput across batch sizes 2 to 64.}
\label{fig:systems}
\end{figure*}
\begin{table*}[t]
\centering
\footnotesize
\setlength{\tabcolsep}{0pt}
\begin{tabular*}{\textwidth}{@{}l@{\extracolsep{\fill}} c@{\extracolsep{0pt}\hspace{10pt}} c@{\extracolsep{0pt}\hspace{10pt}} c@{\extracolsep{\fill}} c@{\extracolsep{0pt}\hspace{10pt}} c@{\extracolsep{0pt}\hspace{10pt}} c@{\extracolsep{\fill}} c@{\extracolsep{0pt}\hspace{10pt}} c@{\extracolsep{0pt}\hspace{10pt}} c@{}}
\toprule
 & \multicolumn{3}{c}{\textbf{Full KV}} & \multicolumn{3}{c}{\textbf{SnapKV}} & \multicolumn{3}{c}{\textbf{BridgeChain}} \\
\cmidrule{2-4} \cmidrule{5-7} \cmidrule{8-10}
\textbf{Length} & \textbf{TTFT} & \textbf{TPOT} & \textbf{VRAM} & \textbf{TTFT} & \textbf{TPOT} & \textbf{VRAM} & \textbf{TTFT} & \textbf{TPOT} & \textbf{VRAM} \\
\midrule
4K & $284.9$ & $30.28$ & $14.93$ & $301.4$ & $30.55$ & $14.93$ & $323.1$ & $31.12$ & $15.17$ \\
8K & $590.3$ & $30.78$ & $15.69$ & $617.7$ & $30.78$ & $15.69$ & $643.7$ & $30.68$ & $16.19$ \\
16K & $1{,}306.4$ & $30.94$ & $17.22$ & $1{,}346.2$ & $31.88$ & $17.22$ & $1{,}390.7$ & $31.35$ & $18.23$ \\
32K & $3{,}162.1$ & $30.47$ & $20.27$ & $3{,}238.1$ & $30.81$ & $20.28$ & $3{,}308.9$ & $30.85$ & $22.30$ \\
64K & $8{,}575.4$ & $30.35$ & $26.38$ & $8{,}705.5$ & $30.83$ & $26.41$ & $8{,}861.8$ & $31.27$ & $30.46$ \\
128K & $26{,}698.9$ & $30.59$ & $38.60$ & $26{,}955.2$ & $30.76$ & $38.65$ & $27{,}213.1$ & $30.66$ & $46.76$ \\
\bottomrule
\end{tabular*}
\caption{Single-request time to first token (TTFT) and time per output token (TPOT) in ms, and peak prefill VRAM in GiB on Qwen2.5-7B-Instruct from 4K to 128K at per-head KV budget $B=512$ with tracing fully active at $\alpha=1$ on an A100-80GB GPU.}
\label{tab:systems}
\end{table*}

\paragraph{Single-request long-sequence overhead analysis.}
Figure~\ref{fig:systems}(a) and Table~\ref{tab:systems} evaluate the single-request running overhead of Qwen2.5-7B-Instruct from 4K up to 128K, where lengths above 32K run synthetic token sequences under the default model weights to measure kernel and memory scaling only. Because the on-chip fused Triton kernels eliminate intermediate-matrix global-memory reads and writes, online tracing in BridgeChain runs up to $10.25\times$ faster at 128K than the unfused chunked PyTorch implementation. At per-head KV budget $B=512$ with tracing fully active at $\alpha=1$, the added time-to-first-token overhead relative to SnapKV drops from 7.20\% at 4K to 3.30\% and 44.5 ms with 1.01 GiB transient VRAM at the 16K evaluation length, and amortizes to 0.96\% and 257.8 ms at 128K. The measured 128K peak VRAM delta of 8.11 GiB closely matches the 8.10 GiB theoretical Stage-1 buffer size from Section~\ref{sec:lse_capture}. An additional single-request profile on Qwen2.5-14B-Instruct with $L_p=12$ and $B=512$ shows the same scaling, with added TTFT amortizing from 80.5 ms or 2.81\% at 16K through 157.2 ms or 2.21\% at 32K to 278.4 ms or 1.41\% at 64K, transient peak VRAM increasing by 2.26, 4.53, and 9.09 GiB, and zero extra persistent prompt KV. Because probed-layer buffers are released right before compaction, both the compacted prompt KV budget and per-token decoding latency stay consistent with SnapKV.

\paragraph{Multi-concurrency batched serving overhead analysis.}
Figure~\ref{fig:systems}(b) and Figure~\ref{fig:systems}(c) evaluate multi-concurrency serving performance across batch sizes from 2 to 64 at 16K context and per-head KV budget $B=256$. When decoding 1,024 steps after per-request prefill in our static-batching prototype, Full KV exhausts the 80 GiB GPU memory at 32-way concurrency by keeping the full cache resident. In contrast, BridgeChain releases its probed-layer buffers at the end of each prefill, so the GPU holds at most the transient buffer of a single request at any moment. Across batch sizes 2 to 64, peak memory increases by approximately 0.95 GiB over SnapKV, while end-to-end output throughput including sequential prefill stays consistent with SnapKV throughout and reaches $1.21\times$ Full KV at 16-way concurrency, with pure decoding throughput reaching $1.39\times$ Full KV.

\begin{figure*}[t]
\centering
\includegraphics[width=0.90\textwidth]{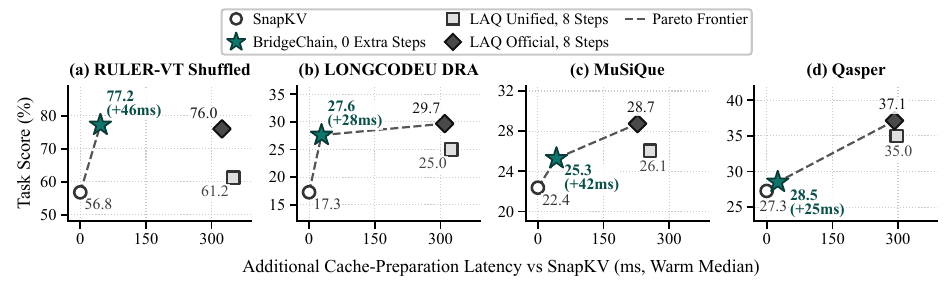}
\caption{Accuracy versus additional cache-preparation latency against LAQ on Qwen2.5-7B-Instruct at per-head KV budget $B=256$ on an A100-80GB GPU. Dashed curves mark non-dominated Pareto frontiers from Table~\ref{tab:laq_full}.}
\label{fig:laq_pareto}
\end{figure*}
\begin{table*}[t]
\centering
\footnotesize
\setlength{\tabcolsep}{0pt}
\begin{tabular*}{\textwidth}{@{}l@{\extracolsep{\fill}} c@{\extracolsep{0pt}\hspace{4.5pt}} c@{\extracolsep{0pt}\hspace{4.5pt}} c@{\extracolsep{0pt}\hspace{4.5pt}} c@{\extracolsep{\fill}} c@{\extracolsep{0pt}\hspace{4.5pt}} c@{\extracolsep{0pt}\hspace{4.5pt}} c@{\extracolsep{\fill}} c@{\extracolsep{0pt}\hspace{4.5pt}} c@{}}
\toprule
\textbf{Benchmark} & \multicolumn{4}{c}{\textbf{Task Score, \%}} & \multicolumn{3}{c}{\textbf{Additional Latency, ms}} & \multicolumn{2}{c}{\textbf{Ratio vs.\ BridgeChain}} \\
\cmidrule{2-5} \cmidrule{6-8} \cmidrule{9-10}
 & \textbf{SnapKV} & \textbf{LAQ} & \textbf{LAQ} & \textbf{BridgeChain} & \textbf{LAQ} & \textbf{LAQ} & \textbf{BridgeChain} & \textbf{LAQ} & \textbf{LAQ} \\
 &  & \textbf{Unified} & \textbf{Official} &  & \textbf{Unified} & \textbf{Official} &  & \textbf{Unified} & \textbf{Official} \\
\midrule
RULER-VT Shuffled & $56.80$ & $61.20$ & $76.00$ & $\mathbf{77.20}$ & $+349.4$ & $+323.5$ & $\mathbf{+45.9}$ & $7.61\times$ & $7.05\times$ \\
LONGCODEU DRA & $17.27$ & $25.02$ & $\mathbf{29.69}$ & $27.61$ & $+324.5$ & $+309.6$ & $\mathbf{+28.4}$ & $11.43\times$ & $10.91\times$ \\
MuSiQue & $22.36$ & $26.05$ & $\mathbf{28.74}$ & $25.28$ & $+256.1$ & $+227.5$ & $\mathbf{+42.4}$ & $6.04\times$ & $5.37\times$ \\
Qasper & $27.27$ & $34.98$ & $\mathbf{37.13}$ & $28.52$ & $+297.0$ & $+291.9$ & $\mathbf{+25.3}$ & $11.74\times$ & $11.54\times$ \\
\bottomrule
\end{tabular*}
\caption{Accuracy and additional cache-preparation latency against Lookahead Q-Cache (LAQ) on Qwen2.5-7B-Instruct at budget $B=256$ on an A100-80GB GPU across the first $n=50$ RULER-VT Shuffled prompts from seeds 5000 to 5049, LONGCODEU DRA $n=53$, MuSiQue $n=160$, and Qasper $n=160$, with warm median latency measured over $n=25$ prompts per task. Bold marks the best score or lowest extra latency per row.}
\label{tab:laq_full}
\end{table*}
\begin{table*}[t]
\centering
\footnotesize
\setlength{\tabcolsep}{0pt}
\begin{tabular*}{\textwidth}{@{}l@{\extracolsep{\fill}} c c c c@{}}
\toprule
\textbf{Method, Per-Head Budget $B=256$} & \textbf{RULER-VT Shuffled} & \textbf{LONGCODEU DRA} & \textbf{MuSiQue} & \textbf{Qasper} \\
\midrule
SnapKV & $56.8$ & $17.27$ & $22.36$ & $27.31$ \\
Two-Round SnapKV & $18.0$ & $19.00$ & $24.33$ & $26.16$ \\
CPU BM25 Matched & $\mathbf{92.4}$ & $17.89$ & $24.67$ & $25.66$ \\
CPU BM25 Cap-56 & $92.0$ & $15.85$ & $\mathbf{25.33}$ & $25.68$ \\
\textbf{BridgeChain} & $77.2$ & $\mathbf{27.61}$ & $25.28$ & $\mathbf{28.57}$ \\
\bottomrule
\end{tabular*}
\caption{Same-protocol heuristic alternatives in percent on Qwen2.5-7B-Instruct at per-head KV budget $B=256$ across the first $n=50$ RULER-VT Shuffled prompts from seeds 5000 to 5049, LONGCODEU DRA $n=53$, MuSiQue $n=160$, and Qasper $n=160$. All variants share one prefill and equal-budget batched decoding per prompt with strict donor exclusion, introducing sub-0.1 percentage-point BF16 batching drift relative to Table~\ref{tab:laq_full} on Qasper.}
\label{tab:ortho_compact}
\end{table*}

\section{Alternative Comparison Details}
\label{app:alternatives}

\paragraph{LAQ accuracy-latency trade-off analysis.}
Figure~\ref{fig:laq_pareto} and Table~\ref{tab:laq_full} detail the accuracy and added-latency comparison of Section~\ref{sec:eval_laq} against Lookahead Q-Cache (LAQ) \citep{wang2025laq} at per-head KV budget $B=256$, reproducing the default enhanced configuration \mbox{LAQ++} from the original paper that concatenates the trailing observation window. LAQ first greedily generates 8 lookahead tokens using a temporary compressed cache, then concatenates the trailing window and rescores prefix slots. Under the original default setting, LAQ Official keeps no leading sink slots and retains only 8 trailing window tokens in the final cache, freeing 60 more historical slots than our $S=4$ and $W=64$ protocol. In contrast, LAQ Unified aligns the head and tail guaranteed slots to $S=4$ and $W=64$. Serially executing 8 decoding forward passes adds a median of 227.5 to 349.4 ms for the two LAQ variants, which is $5.37\times$ to $11.74\times$ the 25.3 to 45.9 ms added cost of BridgeChain. Across the three multi-hop benchmarks, BridgeChain averages 5.94 percentage points above same-protocol LAQ Unified, lifting Exact-5 on RULER-VT Shuffled from 4.00\% to 38.00\%. Against LAQ Official with 60 extra historical slots, BridgeChain scores 1.20 percentage points higher on RULER-VT Shuffled and 2.08 and 3.46 percentage points lower in point estimate on LONGCODEU DRA and MuSiQue. Direct paired bootstrap 95\% confidence intervals contain zero on all three multi-hop tasks. LAQ Official achieves a statistically significant advantage only on single-document Qasper, improving F1 by 8.61 percentage points by surfacing answer clues through its first 8 generated tokens at an added latency of 291.9 ms. Thus, on multi-hop reasoning, BridgeChain lies on the measured low-latency high-accuracy Pareto frontier without extra decoding forward passes.

\paragraph{Zero-extra-decode heuristic alternative comparison.}
Table~\ref{tab:ortho_compact} presents the same-protocol comparison of the zero-extra-decode heuristic alternatives from Section~\ref{sec:eval_ortho} on four representative benchmarks. Here RULER-VT Shuffled uses the first 50 prompts of the held-out set from seeds 5000 to 5049 with same-batch decoding, and all variants keep $S=4$ leading sink slots, a $W=64$ trailing window, and strict donor exclusion. Two-round one-way SnapKV uses the hop-1 anchor local span as the second-round query window to rescore earlier context in one direction. Iterative CPU BM25 \citep{robertson2009bm25} performs 5-hop retrieval by lexical overlap under two variants. CPU BM25 Matched aligns to the actual per-head replacement slots, whereas CPU BM25 Cap-56 applies a uniform 56-slot and 30\% free-slot cap across all heads without soft routing or SNR gating. Because the causal mask prevents an anchor from attending forward to later hops and the second round applies plain attention pooling without specificity filtering, two-round one-way SnapKV fills its matched replacement quota with diffuse backward template tokens, evicting useful base slots and dropping recall on RULER-VT Shuffled from 56.8\% under SnapKV to 18.0\%, while also underperforming BridgeChain on the other three tasks. Iterative CPU BM25 achieves higher recall on RULER-VT Shuffled, where variable names repeat verbatim, and approaches BridgeChain on MuSiQue. On the code-dependency benchmark LONGCODEU DRA, 82.6\% of traced edges share code tokens, yet common identifiers recur across many unrelated functions. Pure lexical CPU BM25 therefore scores only 15.85\% to 17.89\%, trailing the 27.61\% of BridgeChain by 9.72 to 11.76 percentage points. The two alternatives thus exhibit complementary failure modes on these benchmarks, whereas bidirectional tracing with causal LSE in self-attention space handles both shuffled positions and structurally ambiguous code dependencies.

\section{Component Ablation and Generalization Sensitivity Analysis}
\label{app:scaling_sens}

\begin{figure*}[t]
\centering
\includegraphics[width=0.86\textwidth]{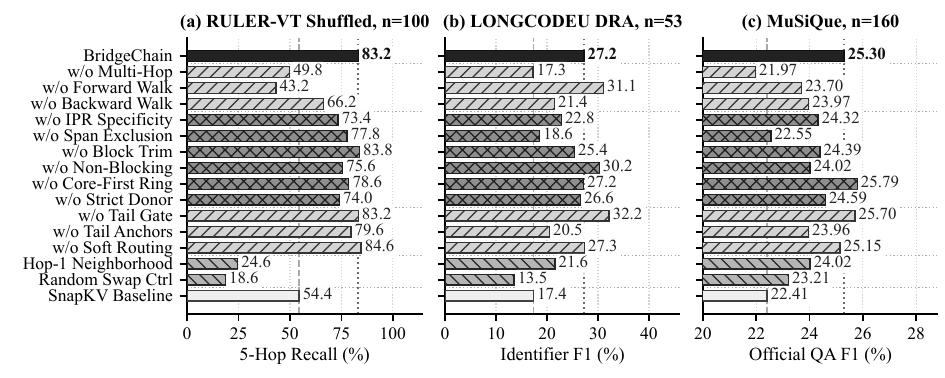}
\caption{16-variant SnapKV ablation on Qwen2.5-7B-Instruct at per-head KV budget $B=256$ across RULER-VT Shuffled, LONGCODEU DRA, and MuSiQue under a shared prefill and equal-budget batched decoding.}
\label{fig:ablation}
\end{figure*}
\begin{figure*}[t]
\centering
\includegraphics[width=0.86\textwidth]{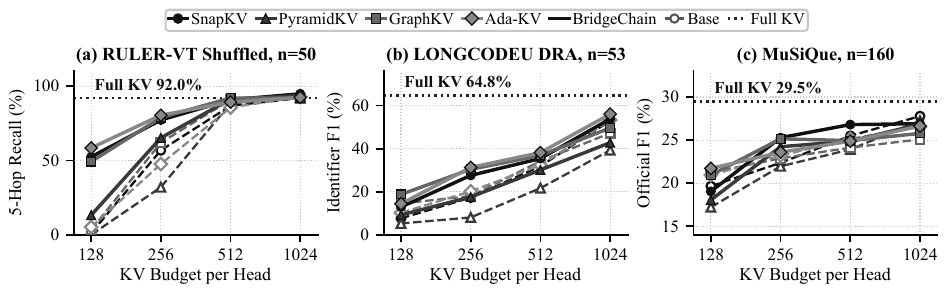}
\caption{Multi-budget generalization across per-head KV budgets $B \in \{128, 256, 512, 1024\}$ and all four base compressors on Qwen2.5-7B-Instruct. (a) First $n=50$ RULER-VT Shuffled prompts from seeds 5000 to 5049. (b) LONGCODEU DRA with $n=53$. (c) MuSiQue with $n=160$.}
\label{fig:budget_scaling}
\end{figure*}
\begin{figure*}[t]
\centering
\includegraphics[width=0.86\textwidth]{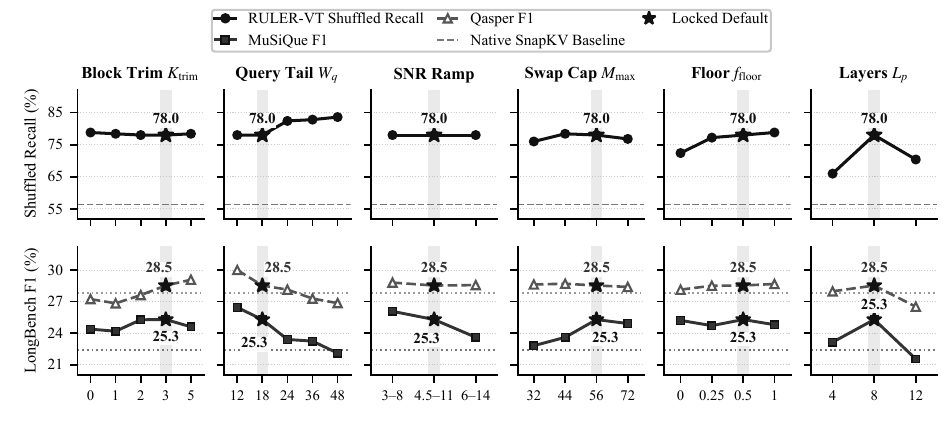}
\caption{Post-hoc sensitivity scan across six core hyperparameters on the frozen configuration of Qwen2.5-7B-Instruct at per-head KV budget $B=256$. Top row reports recall on the first $n=50$ RULER-VT Shuffled prompts from seeds 5000 to 5049 in a 20-variant shared batch, introducing 0.4 to 0.8 percentage-point BF16 batching drift relative to Tables~\ref{tab:laq_full} and~\ref{tab:ortho_compact}, bottom row reports MuSiQue and Qasper QA F1 with $n=160$, stars mark Table~\ref{tab:hyperparams} defaults, and dashed lines mark native SnapKV.}
\label{fig:p1_sens}
\end{figure*}
\begin{table*}[t]
\centering
\footnotesize
\setlength{\tabcolsep}{0pt}
\begin{tabular*}{\textwidth}{@{}l@{\extracolsep{\fill}} c c@{\extracolsep{0pt}\hspace{32pt}} c@{\extracolsep{0pt}\hspace{32pt}} c@{}}
\toprule
\textbf{16K Benchmark and Metric} & \textbf{SnapKV} & \multicolumn{3}{c}{\textbf{BridgeChain}} \\
\cmidrule{3-5}
 &  & \textbf{$T_{\max}=3$} & \textbf{$T_{\max}=5$} & \textbf{$T_{\max}=7$} \\
\midrule
RULER-VT 5-Hop Shuffled, Entity Recall & $56.40$ & $57.60$ & $\mathbf{79.20}^*$ & $\mathbf{79.20}^*$ \\
RULER-VT 5-Hop Shuffled, Full-Chain Exact-5 & $2.0$ & $4.0$ & $\mathbf{34.0}$ & $\mathbf{34.0}$ \\
\midrule
RULER-VT 7-Hop Shuffled, Entity Recall & $36.57$ & $38.57$ & $60.57^*$ & $\mathbf{79.14}^*$ \\
RULER-VT 7-Hop Shuffled, Full-Chain Exact-7 & $0.0$ & $0.0$ & $0.0$ & $\mathbf{18.0}$ \\
\bottomrule
\end{tabular*}
\caption{Chain-depth generalization in percent across maximum hop caps $T_{\max} \in \{3, 5, 7\}$ on Qwen2.5-7B-Instruct with SnapKV at per-head KV budget $B=256$ over an independent variable-hop prompt set from seeds 6200 to 6249 with $n=50$ prompts each for 16K shuffled 5-hop and unseen 7-hop chains. Default BridgeChain uses $T_{\max}=5$, bold marks the highest score per row, and $^*$ marks paired bootstrap 95\% CIs above SnapKV.}
\label{tab:gen_ext}
\end{table*}
\begin{table*}[t]
\centering
\footnotesize
\setlength{\tabcolsep}{0pt}
\begin{tabular*}{\textwidth}{@{}l@{\extracolsep{\fill}} c c@{\extracolsep{0pt}\hspace{4pt}} c@{\extracolsep{\fill}} c@{\extracolsep{0pt}\hspace{4pt}} c@{\extracolsep{\fill}} c@{\extracolsep{0pt}\hspace{4pt}} c@{\extracolsep{\fill}} c@{\extracolsep{0pt}\hspace{4pt}} c@{}}
\toprule
\textbf{Metric} & \textbf{Full KV} & \multicolumn{2}{c}{\textbf{SnapKV}} & \multicolumn{2}{c}{\textbf{PyramidKV}} & \multicolumn{2}{c}{\textbf{GraphKV}} & \multicolumn{2}{c}{\textbf{Ada-KV}} \\
\cmidrule{3-4} \cmidrule{5-6} \cmidrule{7-8} \cmidrule{9-10}
 &  & \textbf{Base} & \textbf{BridgeChain} & \textbf{Base} & \textbf{BridgeChain} & \textbf{Base} & \textbf{BridgeChain} & \textbf{Base} & \textbf{BridgeChain} \\
\midrule
Entity Recall & $88.00$ & $43.20$ & $\mathbf{78.40}^*$ & $27.20$ & $\mathbf{65.20}^*$ & $60.00$ & $\mathbf{79.20}^*$ & $40.40$ & $\mathbf{74.80}^*$ \\
Full-Chain Exact-5 & $62.00$ & $2.0$ & $\mathbf{34.0}$ & $0.0$ & $\mathbf{14.0}$ & $12.0$ & $\mathbf{34.0}$ & $2.0$ & $\mathbf{32.0}$ \\
\bottomrule
\end{tabular*}
\caption{Context-length generalization in percent on 32K RULER-VT Shuffled under $128\times$ extreme compression at per-head KV budget $B=256$ on Qwen2.5-7B-Instruct over $n=50$ prompts. Bold marks higher paired scores and $^*$ marks paired bootstrap 95\% CIs above Base.}
\label{tab:gen_32k}
\end{table*}

\paragraph{Sixteen-variant component ablation and cross-task patterns.}
Figure~\ref{fig:ablation} presents the 16-variant ablation of Section~\ref{sec:eval_ablation} on Qwen2.5-7B SnapKV at per-head KV budget $B=256$ across three representative benchmarks using equal-budget batched decoding. Because multi-variant batched decoding slightly perturbs BF16 matrix reduction order, scores exhibit a batching difference within 0.6 percentage points on recall and F1 and up to 2.0 percentage points on Exact-5 relative to the single-pair evaluations of Tables~\ref{tab:main_multihop}, \ref{tab:real_qa}, and~\ref{tab:exact5_full}, and all variants are compared in pairs under the same batching schedule. Across the three tasks, RULER-VT Shuffled is the most sensitive to the bidirectional tracing chain. Removing forward column scanning, multi-hop propagation, or backward row scanning drops recall by 40.0, 33.4, and 17.0 percentage points respectively, while replacing with the hop-1 neighborhood or random tokens reaches at most 24.6\%. A separate exact-LSE normalization check on the same 100 prompts confirms that replacing exact causal LSE at 82.6\% recall with Monte-Carlo sampled LSE or a logistic sigmoid drops recall to 58.8\% and 42.8\%. On LONGCODEU DRA, where callee definitions typically precede call sites, removing multi-hop propagation, span exclusion, focused-tail anchors, backward row scanning, or IPR specificity drops identifier F1 by 4.42 to 9.96 percentage points. In contrast, disabling forward column scanning or the SNR tail gate raises F1 by 3.84 and 4.95 percentage points by concentrating quota on upstream definition links. On MuSiQue, which is limited by long-text semantic synthesis, all variants stay within 3.33 percentage points. Removing strict donor exclusion, deferred visited-mask updates, focused-tail anchors, or core-first ring ordering also consistently degrades recall on shuffled five-hop chains, confirming their complementary roles under tight budgets.

\paragraph{Multi-budget and core-hyperparameter robustness.}
Figure~\ref{fig:budget_scaling} evaluates the capacity boundary across per-head KV budgets $B \in \{128, 256, 512, 1024\}$ on Qwen2.5-7B-Instruct under equal-budget batched decoding. Across budgets, recovery gains peak in the tight-to-moderate regime and converge smoothly as capacity approaches Full KV. At $B=128$, BridgeChain raises SnapKV, GraphKV, and Ada-KV by 46.0 to 53.2 percentage points on RULER-VT Shuffled. On LONGCODEU DRA and narrow-deep PyramidKV, the largest gains appear at $B=256$, reaching 9.50 to 12.41 percentage points on DRA because $B=128$ restricts available replacement slots, and all 16 DRA budget-compressor pairs remain positive. On MuSiQue, gains turn consistently slightly positive at $B=256$ and flatten at larger budgets. Figure~\ref{fig:p1_sens} further presents 20-variant batched post-hoc sensitivity scans across six core hyperparameters on the frozen configuration, raising $\rho_{\max}$ to $0.40$ at $M_{\max}=72$ so the cap remains active at $B=256$, where running all 20 variants in one batch on the first 50 RULER-VT prompts from seeds 5000 to 5049 introduces 0.4 to 0.8 percentage-point BF16 batching drift relative to Tables~\ref{tab:laq_full} and~\ref{tab:ortho_compact}. Gate ramp $[\theta_{\text{lo}}, \theta_{\text{hi}}]$, block trim $K_{\text{trim}}$, replacement cap $M_{\max}$, and soft-routing floor $f_{\text{floor}}$ stay stable around the Table~\ref{tab:hyperparams} defaults. Widening the query tail window $W_q$ from 12 to 48 lifts RULER-VT recall from 78.0\% to 83.6\% while lowering MuSiQue and Qasper F1 from 26.45\% and 30.00\% to 22.11\% and 26.86\% due to trailing document leakage. Notably, nearby post-hoc points such as $W_q=12$, scoring 78.0\%, 26.45\%, and 30.00\%, and SNR ramp $[3.0, 8.0]$, scoring 78.0\%, 26.08\%, and 28.81\%, even slightly outperform the dev-locked default at 78.0\%, 25.30\%, and 28.53\% on QA, consistent with no retuning after freezing. On 28-layer Qwen2.5-7B, shrinking $L_p$ to 4 layers may miss retrieval heads while expanding to 12 layers introduces non-retrieval-layer noise. A separate single-factor check on 48-layer Qwen2.5-14B at $B=256$ validates scaling $L_p$ proportionally to depth. Raising $L_p$ from 8 to 12 on Qwen2.5-14B lifts LONGCODEU DRA identifier F1 by 12.37 to 19.15 percentage points across all four compressors with all 95\% CIs above zero, stays within $-0.14$ to $+0.44$ percentage points on MuSiQue, and trades off 1.20 to 8.80 percentage points on RULER-VT Shuffled.

\paragraph{Unseen deep-hop-chain extrapolation analysis.}
Table~\ref{tab:gen_ext} scans the maximum tracing-hop cap $T_{\max} \in \{3, 5, 7\}$ on an independent 50-prompt variable-hop benchmark generated from seeds 6200 to 6249 for 16K shuffled 5-hop and unseen 7-hop chains, distinct from the seeds 5000 to 5049 subset of Tables~\ref{tab:laq_full} and~\ref{tab:ortho_compact}. On the 5-hop chain, $T_{\max}=3$ recovers only shallow-hop evidence due to early truncation. Relaxing the cap from 5 to 7 leaves recall and Exact-5 unchanged at 79.20\% and 34.0\%, confirming that the per-hop threshold step $\Delta\tau$ stops at the chain tail without adding noise. On the unseen 7-hop chain, $T_{\max}=5$ raises recall from 36.57\% under SnapKV to 60.57\%, while Exact-7 stays at 0.0\% because the last two hops are truncated. Relaxing the cap to $T_{\max}=7$ further lifts recall to 79.14\%, adding 18.57 percentage points over $T_{\max}=5$ and 42.57 percentage points over SnapKV while pushing Exact-7 to 18.0\%, showing that the tracing mechanism extrapolates directly to deeper reasoning chains.

\paragraph{Extreme-compression-ratio length extrapolation analysis.}
Table~\ref{tab:gen_32k} evaluates 50 shuffled five-hop prompts at 32K length and per-head KV budget $B=256$, giving $128\times$ compression. As context doubles under fixed slots, base recall drops to between 27.20\% and 60.00\% with Exact-5 between 0.0\% and 12.0\%. BridgeChain lifts recall significantly to between 65.20\% and 79.20\%, gaining 31.70 percentage points on average, and raises Exact-5 to between 14.0\% and 34.0\%. Block-trimmed specificity scoring thus resists background dilution in longer contexts.

\end{document}